\documentclass[10pt,twocolumn,letterpaper]{article}
\usepackage[T1]{fontenc}
\usepackage[pagenumbers]{cvpr}
\usepackage{float}
\usepackage{graphicx,amsmath,amssymb,booktabs,array,multirow}
\usepackage{microtype}
\usepackage{caption}
\usepackage{placeins}
\usepackage{longtable}
\definecolor{cvprblue}{rgb}{0.21,0.49,0.74}
\usepackage[pagebackref,breaklinks,colorlinks,allcolors=cvprblue]{hyperref}
\newcommand{\R}{\mathbb R}
\newcommand{\E}{\mathbb E}
\newcommand{\A}{\mathcal A}
\newcommand{\vect}[1]{\boldsymbol{#1}}

\DeclareMathOperator*{\argmin}{arg\,min}
\def\confName{CVPR}
\def\confYear{2027}

\hypersetup{pdftitle={HiBranch: Hierarchical Implicit Representations for Anatomical Tree Modeling},pdfauthor={Ruochong Lin, Ruizhi Liu, Yihao Qiu, Jiaming Peng, Tao Han, Zhanchuan Cai, Jianjun Zhu}}

\usepackage{cuted}

\title{HiBranch: Hierarchical Implicit Representations for Anatomical Tree Modeling}
\author{%
Ruochong Lin$^{1}$\quad Ruizhi Liu$^{1}$\quad Yihao Qiu$^{1}$\quad Jiaming Peng$^{1}$\\
Tao Han$^{2}$\quad Zhanchuan Cai$^{1}$\quad Jianjun Zhu$^{1,*}$\\[3pt]
{\small $^{1}$School of Computer Science and Engineering, Macau University of Science and Technology, Taipa, Macau 999078, China}\\[2pt]
{\small $^{2}$Frontier Interdisciplinary Domain, Beijing Institute of Technology, Zhuhai, Guangdong 519088, China}\\[3pt]
{\small $^{*}$Corresponding author: \href{mailto:jjzhu@must.edu.mo}{\texttt{jjzhu@must.edu.mo}}}
}

\AtBeginDvi{}
\begin{document}
\maketitle
\begin{strip}
\centering
\includegraphics[width=\textwidth]{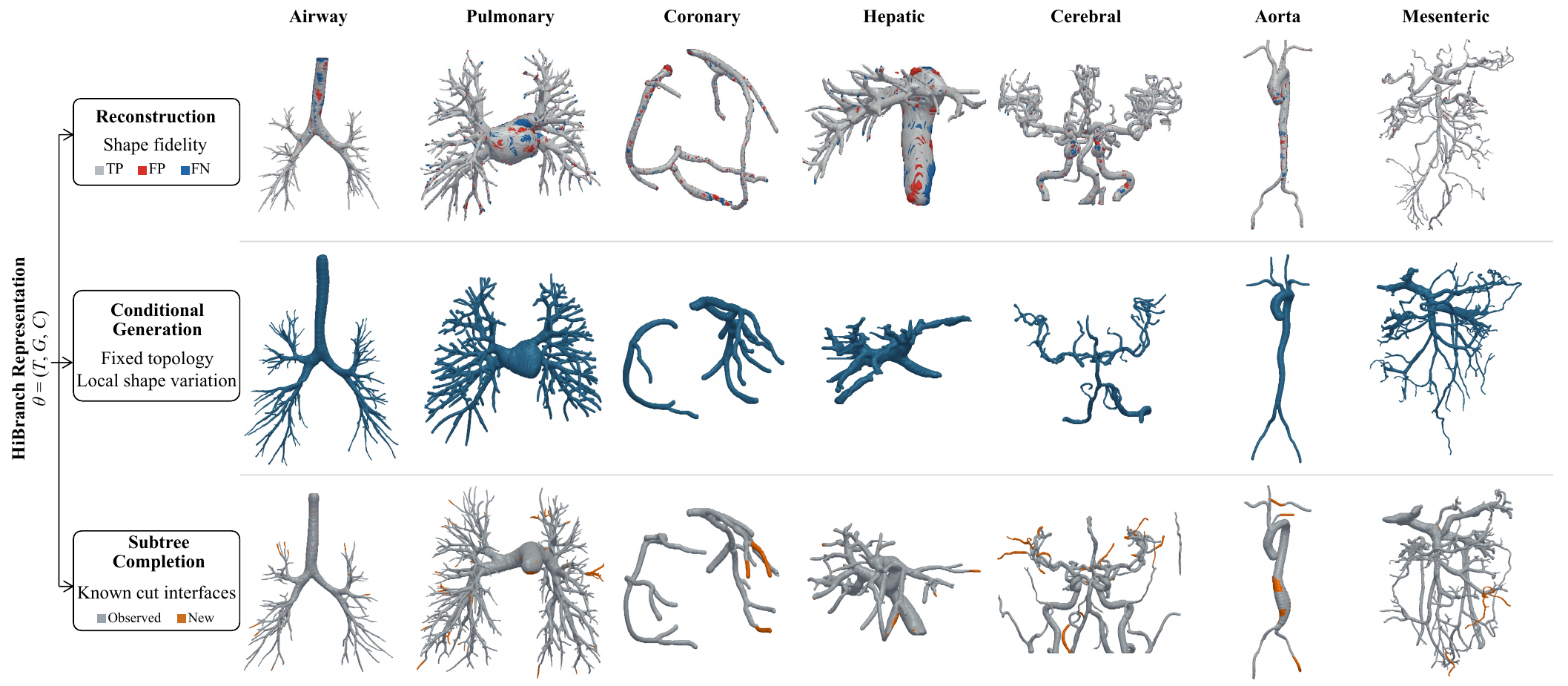}
\captionsetup{hypcap=false}
\captionof{figure}{\textbf{HiBranch supports three tasks across seven anatomies.} Top: reconstruction; gray TP, red FP, blue FN. Middle: local geometry and surface variation with fixed topology, branch endpoints, and scales. Bottom: completion from observed branches and known truncation interfaces; gray observed neighborhood, orange predicted additions. $\theta=(T,G,C)$ denotes the shared instance state. Views within each anatomy share a physical display scale. Selected examples.}
\label{fig:teaser}
\captionsetup{hypcap=true}
\end{strip}

\begin{figure*}[!t]
\centering\includegraphics[width=\textwidth]{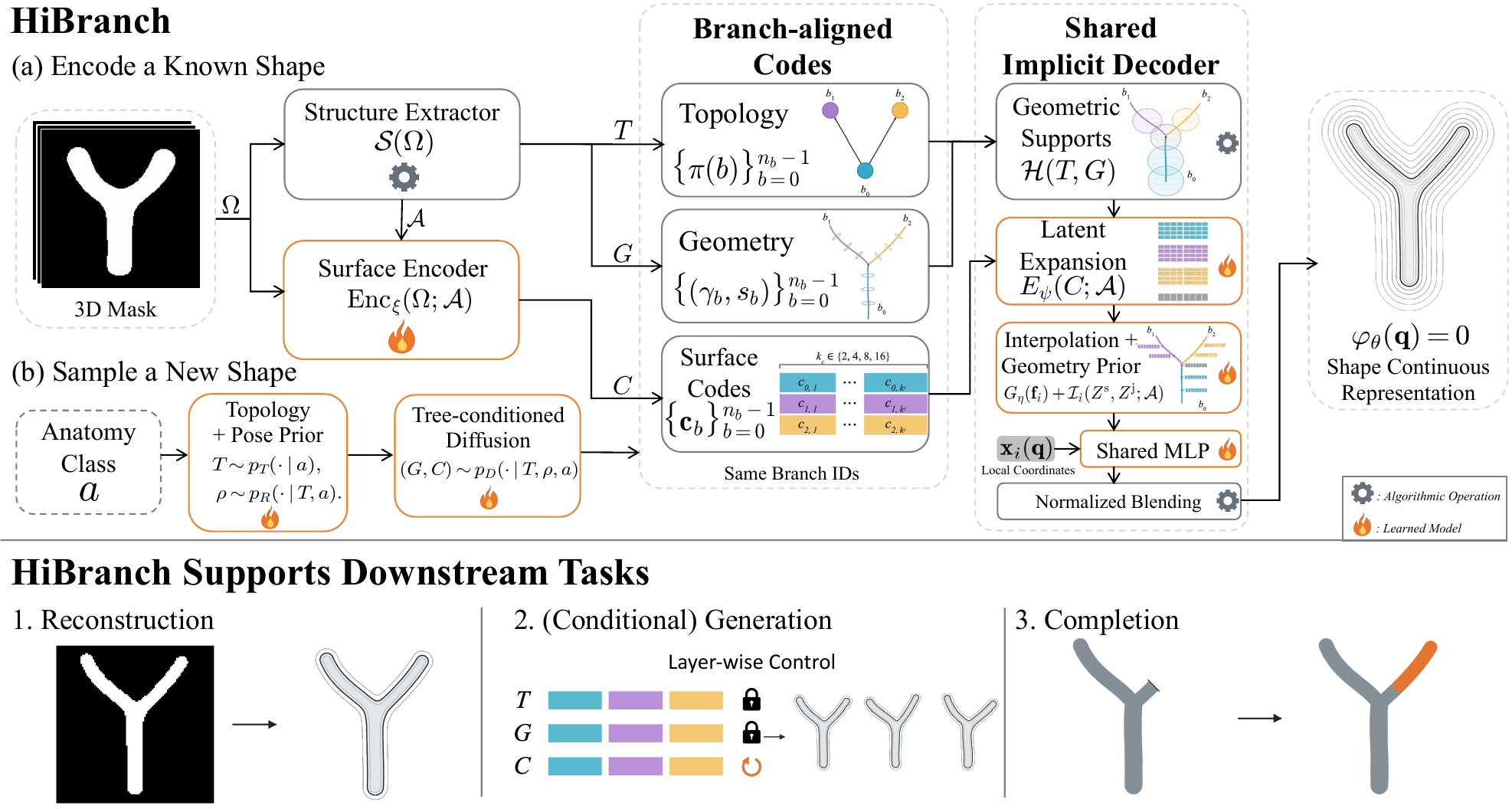}
\caption{\textbf{HiBranch overview.} Deterministic structure extraction and learned surface encoding map known shapes to branch-aligned topology, geometry, and surface codes. Topology/pose priors and tree-conditioned diffusion sample the same state. Both routes use a geometry-supported implicit decoder. Gear/flame symbols distinguish deterministic/learned operations. The bottom row illustrates reconstruction, control, and completion. The text uses the diagram notation $T,G,C$ for topology, geometry, and branch surface codes.}
\label{fig:overview}
\end{figure*}

\begin{abstract}
Compact representations of anatomical trees must preserve thin branches and luminal detail while keeping their structural variables accessible for generation and control. We introduce HiBranch, a hierarchical implicit neural representation that aligns topology, geometric curves, and continuous surface codes through a common branch index. A shared geometry-supported decoder expands short branch codes into local implicit fields and blends them into a continuous surface. This branch alignment gives each surface code an explicit anatomical association, allowing specified or observed branches to define conditions for modeling the remaining structure. The same state supports encoding from observations and anatomy-class-conditioned sampling. Retaining specified variables enables hierarchical and attribute control; observed branches and known truncation interfaces condition subtree completion. We evaluate HiBranch on 6,558 segmented structure records from 14 data sources spanning seven anatomy types. On 1,349 Test structures, HiBranch achieves 93.13\% DSC and 98.98\% clDice, capturing luminal surfaces while preserving thin branching structures. Further experiments show broad reference-shape coverage in generation, controllable anatomical variation, and improved missing-branch recovery over nearest-neighbor retrieval. These results support branch alignment as a common interface for compact reconstruction and conditional modeling of tubular anatomy.
\end{abstract}

\section{Introduction}
Tubular anatomies encode connectivity, branch geometry, and luminal surfaces. Shape-modeling tasks require different subsets of this information: reconstruction fits an observed structure, while conditional synthesis preserves specified properties and varies others. Augmentation around an airway scaffold requires surface variation under fixed geometry; expanding an underrepresented anatomy class requires new configurations. Both need separately accessible structural and surface variables associated with the same branches.

Implicit representations provide continuous surfaces through learned coordinate functions~\cite{park2019deepsdf,mescheder2019occupancy}. Anatomical methods extend them through diffusion over neural fields~\cite{sinha2024trind} and centerline-conditioned tokens~\cite{prabhakar2026vesseltok}. Compactness alone, however, does not specify how connectivity, geometry, and surface detail can be retained or generated separately. Centerline-and-radius models expose structure but restrict luminal detail; learned fields offer surface flexibility but need a correspondence for conditions on identifiable branches. The gap is to carry explicit structural correspondence into surface decoding.

\textbf{HiBranch} (Fig.~\ref{fig:teaser}) aligns topology, branch geometry, and continuous surface codes through a common branch index within each instance. Geometry places local spatial supports; associated codes supply the content decoded around them. A shared implicit decoder blends these predictions into a continuous surface. Branch identity therefore connects structural conditions to the locations where surface content is generated. Retaining geometry while resampling codes varies the lumen around a scaffold; retaining observed branches and known truncation interfaces conditions missing-subtree generation.

Our contributions are:
\begin{itemize}
\item A branch-aligned hierarchical representation with explicit correspondence among topology, geometry, and surface codes, enabling conditions by branch and representation level.
\item A geometry-supported implicit decoder that combines compact instance descriptions with continuous surface reconstruction and high branch retention.
\item A common interface for hierarchical and attribute control and subtree completion, evaluated on 6,558 structure records across seven anatomy types; anatomy-class-conditioned generation achieves reference-shape coverage across four primary anatomies.
\end{itemize}

\section{Related work}
\paragraph{Implicit representations and compact coding.}
DeepSDF~\cite{park2019deepsdf} and Occupancy Networks~\cite{mescheder2019occupancy} learn continuous fields; LDIF~\cite{genova2020ldif} and IF-Net~\cite{chibane2020ifnet} add local elements and spatial feature grids. COIN~\cite{dupont2021coin} stores instance-specific network weights. HiBranch instead associates branch geometry with compact surface codes and decodes local fields through shared networks.

\paragraph{Anatomical representation and generation.}
VAEsselSparse~\cite{prabhakar2026vaessel} compresses vascular occupancy with sparse features; TrIND~\cite{sinha2024trind} diffuses neural-field representations. VesselTok~\cite{prabhakar2026vesseltok} learns centerline-conditioned tokens from pseudo-radius tubular geometry, while VesselGPT~\cite{feldman2025vesselgpt} combines discrete tokens, autoregressive generation, and B-spline cross-sections. HiBranch targets segmented luminal surfaces and exposes topology, geometry, and surface codes as separately accessible conditions.

\paragraph{Structure-conditioned completion.}
PoinTr~\cite{yu2021pointr} and AdaPoinTr~\cite{yu2023adapointr} complete point sets; ShapeFormer~\cite{yan2022shapeformer} and SDFusion~\cite{cheng2023sdfusion} use sparse discrete representations and latent distance fields. DGCI~\cite{zhang2024dgci} combines implicit modeling with reversible geometric correspondence to refine airway surfaces and repair discontinuities. HiBranch studies continuation from known truncation interfaces. The task supplies attachment locations; the representation organizes observed and inferred branches through shared structural variables and local-field decoding.

\section{Method}
\label{sec:method}
Figure~\ref{fig:overview} summarizes encoding, sampling, and shared decoding.

\subsection{Branch-aligned hierarchical representation}\label{sec:representation}
For an anatomical mask $\Omega$ with $n_b$ branches, the instance state separates connectivity, geometry, and surface detail:
\begin{equation}
 \begin{aligned}
 \theta&=(T,G,C),\qquad T=(\mathcal V,\mathcal E),\\
 G&=\{(\gamma_b,s_b)\}_{b=0}^{n_b-1},\qquad
 C=\{\vect c_b\in\R^{k_c}\}_{b=0}^{n_b-1}.
 \end{aligned}
 \label{eq:representation}
\end{equation}
Here $b$ indexes the $n_b$ branches and $k_c$ is code dimension. Topology $T$ is a connectivity graph: nodes $\mathcal V$ are branch endpoints and junctions, and edges $\mathcal E$ are the indexed branches. Geometry pairs a cubic centerline $\gamma_b:[0,1]\to\R^3$ with its median fitted radius $s_b>0$, which sets support spacing and extent. The continuous code $\vect c_b$ represents luminal detail beyond this geometry. A common $b$ aligns all three components within an instance, without cross-subject branch matching.

The Structure Extractor skeletonizes $\Omega$ and fits attached curves, stored as relative offsets and root pose $\rho$ (positions and orientations). Deterministic construction $\mathcal H$ yields supports $\A=\mathcal H(T,G)=\A^{\rm s}\cup\A^{\rm j}$; superscripts $\rm s,j$ denote branch and junction supports:

\begin{equation}
 \begin{aligned}
 \A^{\rm s}&=\{(\vect C_i,R_i,b(i),t_i)\}_{i\in\mathcal I_{\rm s}},\\
 \A^{\rm j}&=\{(\vect C_i,R_i,\jmath(i))\}_{i\in\mathcal I_{\rm j}},\\
 \vect C_i&=\gamma_{b(i)}(t_i),\quad R_i=3s_{b(i)},\quad i\in\mathcal I_{\rm s}.
 \end{aligned}
 \label{eq:supports}
\end{equation}
The sets $\mathcal I_{\rm s},\mathcal I_{\rm j}$ index supports $i$ with center $\vect C_i\in\R^3$ and radius $R_i>0$. Here $b(i)$ identifies the branch, $t_i\in[0,1]$ its proximal-to-distal coordinate, and $\jmath(i)$ the junction index. Junction centers/radii average incident terminal supports. Centers $\vect C_i$ differ from surface codes $C$. The Surface Encoder $C_0=\mathrm{Enc}_\xi(\Omega;\A)$, with learned weights $\xi$, initializes branch codes by pooling radial signed-distance samples, geometric features, and spatial messages.

\subsection{Geometry-supported implicit decoding}\label{sec:decoding}
Latent Expansion $(Z^{\rm s},Z^{\rm j})=E_\psi(C;\A)$, with learned weights $\psi$, produces branch coefficients $Z^{\rm s}_{b,j}\in\R^8$ ($j=0,\ldots,3$) and junction coefficients $Z^{\rm j}_{\jmath}\in\R^8$ for overlapping local fields~\cite{genova2020ldif}. A geometry prior and interpolation give

\begin{equation}
 \begin{gathered}
 \vect z_i=G_\eta(\vect f_i)+\mathcal I_i(Z^{\rm s},Z^{\rm j};\A),\\
 \mathcal I_i(Z^{\rm s},Z^{\rm j};\A)=
 \begin{cases}
 \sum_{j=0}^3 B_{j,3}(t_i)Z^{\rm s}_{b(i),j},&i\in\mathcal I_{\rm s},\\
 Z^{\rm j}_{\jmath(i)},&i\in\mathcal I_{\rm j},
 \end{cases}
 \end{gathered}
 \label{eq:latent}
\end{equation}
The operator $\mathcal I_i$ interpolates branch coefficients or selects a junction coefficient. The support latent $\vect z_i\in\R^8$ adds this result to the geometry-prior network $G_\eta$, whose weights $\eta$ are distinct from instance geometry $G$. Features $\vect f_i$ contain normalized position, log radius, and tangent; $B_{j,3}(t)=\binom{3}{j}t^j(1-t)^{3-j}$ is the cubic Bernstein basis. For query $\vect q\in\R^3$, the shared MLP $F_\omega$ with weights $\omega$ predicts local signed distance~\cite{park2019deepsdf}:

\begin{equation}
 \vect x_i(\vect q)=\frac{\vect q-\vect C_i}{R_i},\qquad
 d_i(\vect q)=R_iF_\omega(\vect z_i,\vect x_i(\vect q)).
 \label{eq:local}
\end{equation}
Here $\vect x_i$ is a dimensionless local coordinate; $R_i$ rescales the normalized network output to physical distance $d_i$. Retained covering supports $\mathcal N(\vect q)$ blend through weights $w_i$ into the continuous field $\varphi_\theta$:
\begin{equation}
 \begin{gathered}
 w_i(\vect q)=[1-\|\vect x_i(\vect q)\|^2]_+^2,\\
 \varphi_\theta(\vect q)=\frac{\sum_{i\in\mathcal N(\vect q)}w_i(\vect q)d_i(\vect q)}{\max\{\sum_{i\in\mathcal N(\vect q)}w_i(\vect q),\varepsilon\}}.
 \end{gathered}
 \label{eq:blend}
\end{equation}
Here $\|\cdot\|$ is the Euclidean norm, $[u]_+=\max(u,0)$, and $\varepsilon>0$ stabilizes normalization. Weights vanish outside supports; unsupported queries are background. The supported zero level set $\varphi_\theta(\vect q)=0$ defines the surface, with positive distances outside. The state $\theta$ varies per instance; network weights are shared.

\paragraph{Surface learning.}
The training objective combines geometric fidelity and latent regularization:
\begin{equation}
 \begin{aligned}
 \mathcal L_{\rm surf}={}&\bigl(L_{\rm dist}+\lambda_s L_{\rm sign}+L_{\rm far}\\
 &+\lambda_c L_{\rm ctr}+L_{\rm vox}\bigr)/h+\lambda_z R_Z.
 \end{aligned}
 \label{eq:surface_loss}
\end{equation}
Voxel scale $h$ normalizes distance-valued losses. The regularizer $R_Z$ sums mean squared entries of $Z^{\rm s},Z^{\rm j}$. $L_{\rm dist}$ fits distances; $L_{\rm sign},L_{\rm far}$ enforce near/off-surface signs; $L_{\rm ctr},L_{\rm vox}$ constrain interior centers and surface-layer voxels. Weights $\lambda_s,\lambda_c,\lambda_z$ balance sign, center, and latent penalties. Encoder/expansion training fine-tunes the readout; reconstruction refines only $C$. Supplementary Sec. S2.3 specifies loss terms and weights.

\subsection{Conditional generation and subtree completion}\label{sec:conditional}
For anatomy class $a$, let $\widetilde G$ collect relative curve offsets and branch scales, decoded with root pose $\rho$ into $G$. The joint conditional distribution factors as
\begin{equation}
 \begin{aligned}
 p(T,\rho,\widetilde G,C\mid a)={}&p_T(T\mid a)p_R(\rho\mid T,a)\\
 &\cdot p_D(\widetilde G,C\mid T,\rho,a).
 \end{aligned}
 \label{eq:factor}
\end{equation}
The distributions $p_T,p_R,p_D$ sample topology, root pose, and geometry/surface codes in order. The topology prior produces rooted trees/forests. A topology-conditioned Transformer samples offsets, scales, and codes through velocity diffusion~\cite{ho2020ddpm,salimans2022progressive} and DDIM~\cite{song2021ddim}.

Let $X_0$ contain transformed, standardized offsets, log scales, and surface codes. At diffusion step $\tau$, $X_\tau=\alpha_\tau X_0+\sigma_\tau\epsilon$: $\alpha_\tau,\sigma_\tau$ scale signal/noise with $\alpha_\tau^2+\sigma_\tau^2=1$, and $\epsilon\sim\mathcal N(0,I)$ has identity covariance $I$. Topology is conditioned separately. For clean known entries $X^{\rm obs}$ in these coordinates and binary mask $M$ (one for known entries), denoising enforces

\begin{equation}
 \begin{aligned}
 X_\tau\leftarrow{}&(1-M)\odot X_\tau\\
 &+M\odot(\alpha_\tau X^{\rm obs}+\sigma_\tau\epsilon^{\rm obs}),
 \end{aligned}
 \label{eq:conditioning}
\end{equation}
where $\odot$ is elementwise multiplication and $\leftarrow$ denotes assignment. Unknown entries remain sampled; known entries use one fixed Gaussian draw $\epsilon^{\rm obs}$ and return to clean values at output. Fixing $T,G,\rho$ samples $C$; fixing $T,\rho$ samples $G,C$. Attribute guidance applies damped Jacobian updates to geometric/scale target residuals, leaving surface codes unchanged. Section~\ref{sec:control} distinguishes code response from selection after rendering.

Subtree completion first samples missing topology at known truncation interfaces and maps observed branches into the expanded branch index. The missing topology is inferred, not supplied. This mapping then defines $M$: diffusion samples new geometry/codes while retaining observed tokens, followed by shared decoding. Local-field interactions near attachments require decoded preservation to be evaluated separately.

\section{Experiments}
\label{sec:experiments}
\subsection{Datasets and experimental setup}
\label{sec:data_protocol}
\paragraph{Data and splits.}
The bank contains 6,558 structures from 14 sources and seven anatomies (Table~\ref{tab:datasets}): 21 source--target entries split into 4,505 Train, 704 Val, and 1,349 Test records. These count structures, not unique patients. Paired targets/modalities share subject groups. Supplied partitions and reserved Test cohorts are retained; other entries use grouped splits. 
\begin{table*}[t]
\centering\small
\caption{\textbf{Data sources and frozen partitions.} Counts are segmented records, not unique patients. The 14 sources yield 21 structure entries.}
\label{tab:datasets}
\setlength{\tabcolsep}{3pt}
\begin{tabular*}{\textwidth}{@{\extracolsep{\fill}}lp{2.5in}lrrrr@{}}
\toprule
Anatomy & Sources & Modality & Total & Train & Val & Test\\
\midrule
Airway & CrossAir-1K; ATM$^{\prime}$22~\cite{zhang2023atm} & CT & 1,287 & 900 & 179 & 208\\
Cerebral & COSTA~\cite{mou2024costa}; TopBrain~\cite{yang2026topbrain} & CTA / TOF-MRA & 403 & 290 & 40 & 73\\
Pulmonary & Lung3D~\cite{xie2026lung3d}; AirRC~\cite{liu2025airrc}; HiPaS~\cite{chu2025hipas}; PARSE~\cite{luo2023parse} & CT / NCCT / CTPA & 2,706 & 1,894 & 270 & 542\\
Coronary & ImageCAS~\cite{zeng2023imagecas} & CCTA & 971 & 683 & 96 & 192\\
Hepatic & HVM~\cite{xie2026hvm}; HVA-CT~\cite{salvi2026hva_paper} & CECT & 683 & 380 & 68 & 235\\
Aortic & TotalSegmentator~\cite{wasserthal2023total,wasserthal2026data}; AVT~\cite{radl2022avt} & CT / CTA & 399 & 279 & 40 & 80\\
Mesenteric & ColonVessels~\cite{hrubovcak2026colon_paper} & CECT & 109 & 79 & 11 & 19\\
\midrule
\multicolumn{3}{l}{\textbf{Total: 7 anatomies / 14 sources / 21 entries}} & \textbf{6,558} & \textbf{4,505} & \textbf{704} & \textbf{1,349}\\
\bottomrule
\end{tabular*}
\end{table*}

\begin{figure*}[!t]
\centering\includegraphics[width=0.90\textwidth]{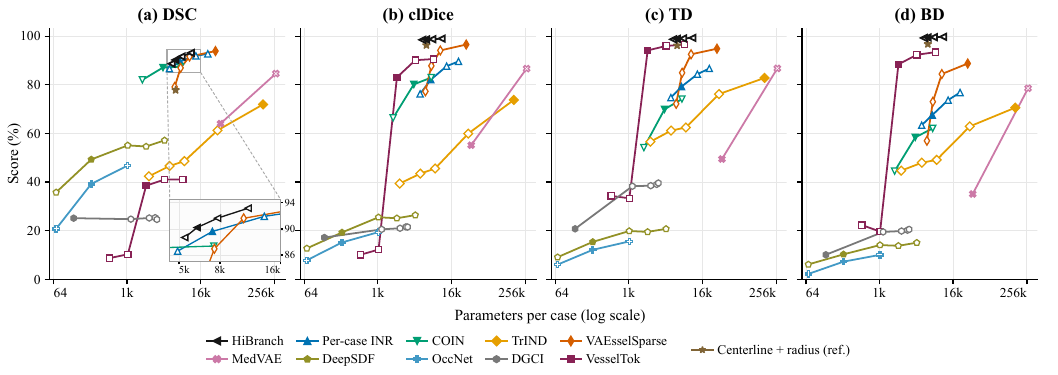}
\caption{\textbf{Reconstruction accuracy versus instance size on 1,349 Test structures.} Equal means of within-entry medians across 21 structure entries. ``Parameters per case'' counts stored instance scalars, including structural side information and excluding shared weights. Each method has one filled reference setting (HiBranch: B4); other capacities are open. HiBranch uses 550-step refinement. DeepSDF/OccNet are project implementations; VesselTok uses pseudo-radius settings.}
\label{fig:reconstruction}
\end{figure*}

\paragraph{Scope and baselines.}
Quantitative reconstruction uses all 1,349 Test records, with Val supporting development and configuration selection. HiBranch supports controllable generation across all seven anatomies (Fig.~\ref{fig:teaser}). Quantitative control comparisons use airway, pulmonary, coronary, and hepatic Val/Test cohorts; completion uses task-specific partial inputs. Baselines comprise Sec. 2 methods, COIN~\cite{dupont2021coin}, MedVAE~\cite{varma2025medvae}, per-instance INR, and centerline-plus-radius references. Anatomy-class-conditioned generation without a target shape is evaluated in Supplementary Secs. S4.1--S4.2.

\paragraph{Metrics.}
Reconstruction uses DSC, clDice~\cite{shit2021cldice}, tree-length detection (TD), and branch detection (BD; at least 80\% reference-branch skeleton coverage). Instance size counts stored scalars including structural information, excluding shared weights. Control separates source alignment, code-space response, and mask-level attribute error normalized by training-set standard deviation. Completion reports missing-region centerline $F_1$ at 2\,mm and observed-region Dice. 

\paragraph{Comparison protocol.}
Comparisons use reference coordinates, frozen case lists, and the same metric definitions within each task. Shared-network checkpoints and reconstruction fitting rules are fixed for Test evaluation. Section~\ref{sec:reconstruction} distinguishes capacity choices. Reconstruction averages within-entry medians equally; task results specify other aggregations, budgets, and finite counts. Qualitative comparisons share cases, views, and scales.

\begin{figure*}[!t]
\centering\includegraphics[width=\textwidth]{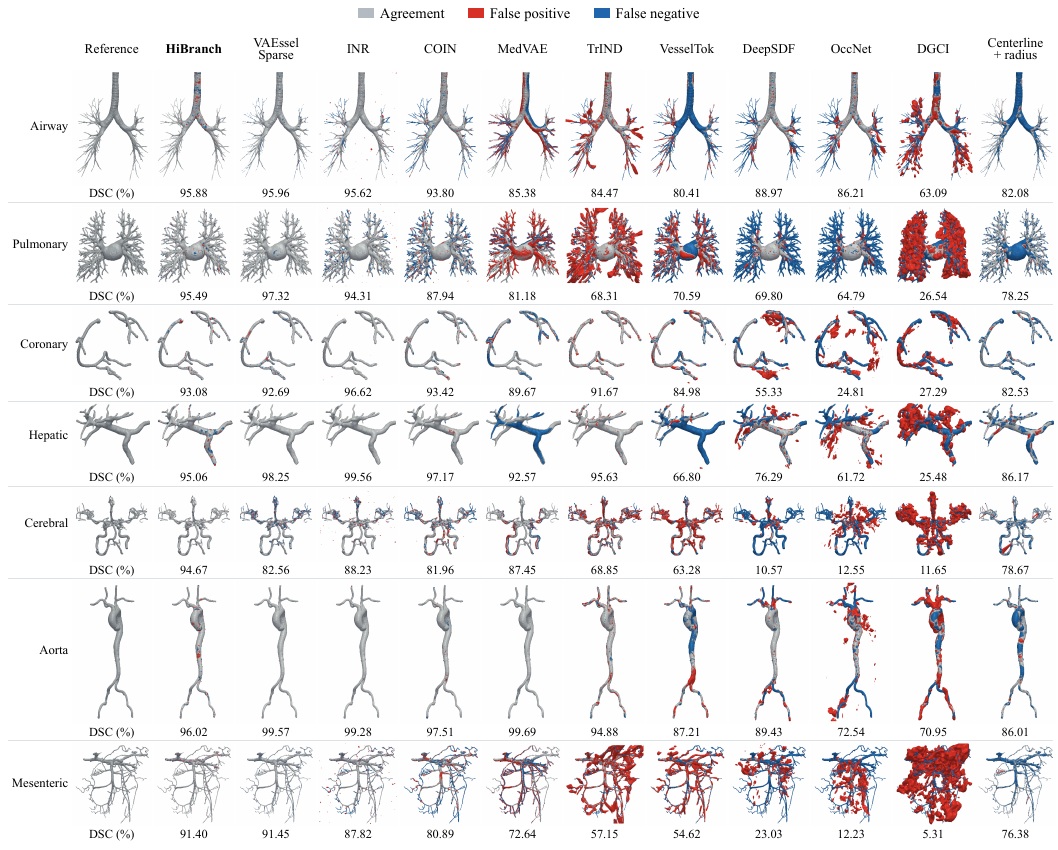}
\caption{\textbf{Reconstruction across seven anatomies.} One validation example per anatomy, selected for HiBranch quality and anatomical clarity. Each method uses its full-validation-DSC-selected setting (Sec.~\ref{sec:reconstruction}). Gray: agreement; red: false positives; blue: false negatives. Values are case DSC (\%). Methods share the case, camera, and physical scale within each row.}
\label{fig:reconstruction_qual}
\end{figure*}

\subsection{Compact reconstruction with high branch retention}\label{sec:reconstruction}
\paragraph{Capacity and branch retention.}
Figure~\ref{fig:reconstruction} shows high branch-sensitive scores across HiBranch's tested capacity range, while volumetric overlap improves as capacity increases. B$k$ denotes per-branch code dimension $k_c=k$. The generative setting B4 reaches 99.46\% BD with approximately 6.2k stored scalars. B16 is the validation-selected setting in Fig.~\ref{fig:reconstruction_qual}. All capacities use the same refinement protocol.

\begin{figure*}[!tp]
\centering\includegraphics[width=\textwidth]{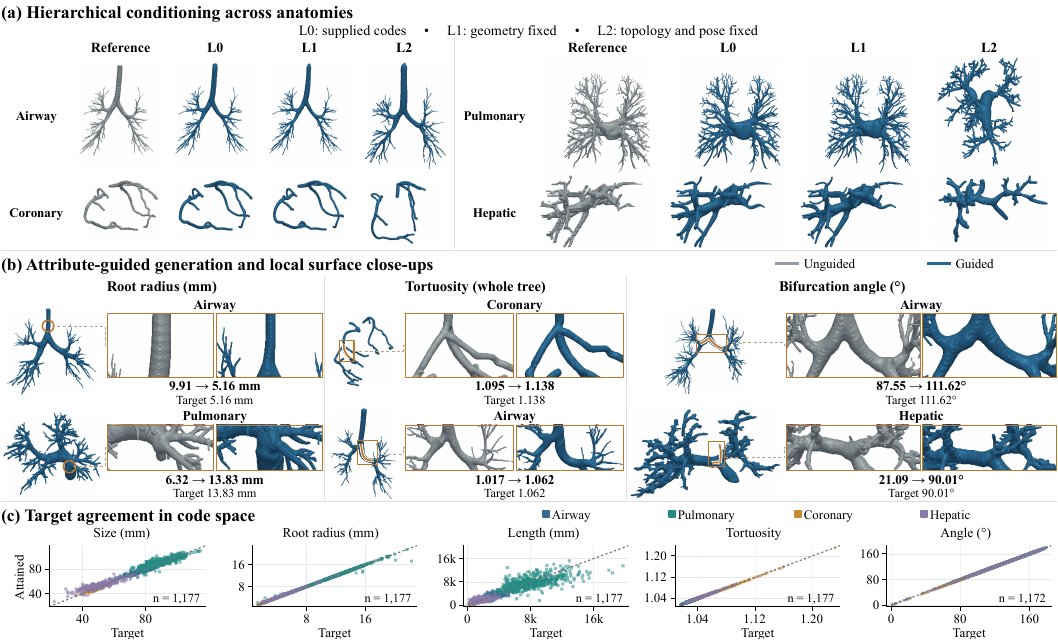}
\caption{\textbf{Hierarchical and attribute control.} (a) Four-anatomy L0/L1/L2 examples. (b) Unguided/guided local pairs share view and scale; values measure archived codes. (c) All finite Test target/attained pairs, with equality lines. Table~\ref{tab:control} measures rendered masks; Sec.~\ref{sec:control} distinguishes the two measurement spaces.}
\label{fig:control}
\par\medskip
\begin{minipage}{\textwidth}
\captionsetup{type=table}

\centering\footnotesize\setlength{\tabcolsep}{3pt}
\caption{\textbf{Attribute and hierarchical control.} (a) Normalized mask errors, averaged equally across four anatomies. Guided denotes code guidance; select (8) uses eight rendered candidates. Radius is root radius. Planned Val/Test counts: 613/1,177. (b) DSC/clDice (\%) use equal-entry median aggregation; L2 measures source alignment under partial conditioning. All controls use the frozen base generator.}
\label{tab:control}
\noindent
\begin{minipage}[t]{0.665\textwidth}
\vspace{0pt}\centering\footnotesize
\textbf{(a) Mask-level attribute errors $\downarrow$}\par\smallskip
\setlength{\tabcolsep}{2pt}
\begin{tabular*}{\linewidth}{@{\extracolsep{\fill}}llrrrrrr@{}}
\toprule
Split & Method & Size & Radius & Length & Tort. & Angle & Finite $n$\\
\midrule
Val & HiBranch: unguided & 1.411 & 1.141 & 1.172 & 1.003 & 0.986 & 607--608\\
Val & HiBranch: guided & 0.764 & 1.080 & 0.591 & 0.980 & 0.987 & 515--613\\
Val & HiBranch: select (8) & 0.448 & \textbf{0.303} & 0.795 & \textbf{0.327} & \textbf{0.252} & 612--613\\
Val & VesselTok: unguided & 1.462 & 1.760 & 1.185 & 1.834 & 1.168 & 610\\
Val & VesselTok: select (8) & \textbf{0.315} & 1.409 & \textbf{0.402} & 0.580 & 0.313 & 613\\
\midrule
Test & HiBranch: unguided & 1.353 & 1.207 & 1.061 & 1.056 & 1.080 & 1162--1168\\
Test & HiBranch: guided & 0.697 & 1.092 & 0.564 & 1.023 & 1.077 & 1033--1176\\
Test & HiBranch: select (8) & 0.455 & \textbf{0.362} & 0.709 & \textbf{0.318} & \textbf{0.290} & 1177\\
Test & VesselTok: unguided & 1.451 & 1.693 & 1.077 & 1.868 & 1.138 & 1172\\
Test & VesselTok: select (8) & \textbf{0.292} & 1.333 & \textbf{0.311} & 0.629 & 0.298 & 1177\\
\bottomrule
\end{tabular*}
\end{minipage}\hfill
\begin{minipage}[t]{0.32\textwidth}
\vspace{0pt}\centering\footnotesize
\textbf{(b) Hierarchical alignment $\uparrow$}\par\smallskip
\setlength{\tabcolsep}{2pt}
\begin{tabular*}{\linewidth}{@{\extracolsep{\fill}}llrrr@{}}
\toprule
Split & Level & DSC & clDice & $n/N$\\
\midrule
Val & L0 & 90.08 & 98.77 & 613/613\\
Val & L1 & 82.26 & 97.66 & 613/613\\
Val & L2 & 18.35 & 5.21 & 611/613\\
\midrule
Test & L0 & 90.43 & 98.74 & 1177/1177\\
Test & L1 & 82.85 & 97.76 & 1177/1177\\
Test & L2 & 17.90 & 4.63 & 1168/1177\\
\bottomrule
\end{tabular*}
\par\smallskip\raggedright
L0: all codes fixed.\\
L1: geometry fixed, sample $C$.\\
L2: topology fixed, sample $G,C$.\\
L1/L2 also retain root pose.
\end{minipage}

\end{minipage}
\end{figure*}

\paragraph{Accuracy and compactness.}
B16 uses approximately 40\% of the instance scalars of the highest-DSC VAEsselSparse setting, reaching 93.13\% versus 93.88\% DSC and 99.74\% versus 88.76\% BD. At a B4-like budget, centerline-plus-radius preserves centerline coverage but has lower overlap, motivating joint structure/surface assessment.

\paragraph{Error morphology.}
Figure~\ref{fig:reconstruction_qual} uses one validation case per anatomy and one highest-validation-DSC setting per displayed implementation, fixed across anatomies. HiBranch retains dense airway/pulmonary branching and fine cerebral/mesenteric segments. HiBranch's residual errors occur along boundaries and terminals. VesselTok uses the true-radius adaptation here; Fig.~\ref{fig:reconstruction} uses its pseudo-radius sweep.

\subsection{Control through structure and anatomical attributes}\label{sec:control}
\paragraph{Hierarchical control.}
Figure~\ref{fig:teaser} shows seven-anatomy local geometry/surface variation with fixed topology, endpoints, and scales. Figure~\ref{fig:control} and Table~\ref{tab:control} evaluate L0 (all variables supplied), L1 (only surface codes sampled), and L2 (geometry and codes sampled with topology/pose fixed). L1 Test clDice remains close to L0 (97.76\% versus 98.74\%; Table~\ref{tab:control}b), supporting strong centerline alignment despite surface changes (Fig.~\ref{fig:control}(a)). For L2, source overlap measures conditional alignment rather than reconstruction.
\begin{figure*}[!tp]
\centering\includegraphics[width=0.96\textwidth]{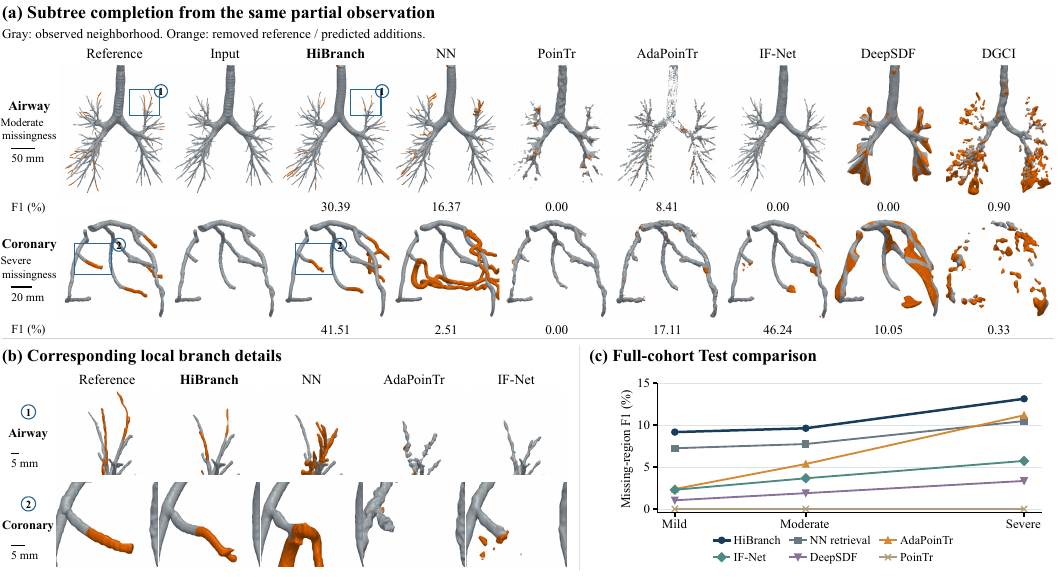}
\caption{\textbf{Subtree completion.} (a) Selected Test cases: Reference, Input, HiBranch, then baselines, sharing input, view, scale, and $k=0$. Gray marks observed neighborhoods; orange marks removed reference or predicted additions. (b) Boxes locate matched close-ups; scores in (a) measure the full missing region. (c) Full-cohort tier means, averaging candidates first. Mild/moderate/severe remove 5--15/15--35/35--65\% of leaves. Section~\ref{sec:completion} specifies selection and coverage.}
\label{fig:completion}
\par\medskip
\begin{minipage}{\textwidth}
\captionsetup{type=table}
\caption{\textbf{Test subtree completion.} Missing-centerline $F_1$ (2\,mm) and observed Dice $D_O$ (\%; $\uparrow$). $K$ candidates/input are averaged before equal-tier aggregation. Counts: finite/available inputs; one reference centerline is empty. t10/t25/t50: mild/moderate/severe. $^\dagger$GT topology supplies extra information; excluded from bold comparisons.}
\label{tab:completion}
\begin{minipage}[t]{0.49\textwidth}
\centering\small\setlength{\tabcolsep}{2pt}
\begin{tabular*}{\linewidth}{@{\extracolsep{\fill}}lrrrrrr@{}}
\toprule
\multicolumn{7}{@{}l}{\textit{(a) Full cohort: 2,840 / 2,841}}\\
Method & $K$ & t10 & t25 & t50 & Mean $F_1$ & $D_O$\\
\midrule
NN retrieval & 1 & 7.26 & 7.76 & 10.49 & 8.50 & 82.80\\
PoinTr & 1 & 0.02 & 0.03 & 0.02 & 0.02 & 71.68\\
AdaPoinTr & 1 & 2.40 & 5.38 & 11.18 & 6.32 & 28.98\\
IF-Net & 1 & 2.31 & 3.68 & 5.75 & 3.91 & \textbf{90.38}\\
DeepSDF & 1 & 1.07 & 1.91 & 3.37 & 2.12 & 53.64\\
HiBranch & 4 & \textbf{9.18} & \textbf{9.63} & \textbf{13.14} & \textbf{10.65} & 85.72\\
\midrule
GT topology$^\dagger$ & 4 & 10.50 & 11.94 & 17.22 & 13.22 & 87.49\\
\bottomrule\end{tabular*}
\end{minipage}\hfill
\begin{minipage}[t]{0.49\textwidth}
\centering\small\setlength{\tabcolsep}{2pt}
\begin{tabular*}{\linewidth}{@{\extracolsep{\fill}}lrrrrrr@{}}
\toprule
\multicolumn{7}{@{}l}{\textit{(b) DGCI-matched cohort: 209 / 210}}\\
Method & $K$ & t10 & t25 & t50 & Mean $F_1$ & $D_O$\\
\midrule
NN retrieval & 1 & 6.29 & 7.08 & 7.23 & 6.86 & 77.61\\
PoinTr & 1 & 0.02 & 0.04 & 0.03 & 0.03 & 70.94\\
AdaPoinTr & 1 & 2.34 & 5.24 & 7.57 & 5.05 & 30.63\\
IF-Net & 1 & 1.73 & 2.94 & 4.08 & 2.92 & \textbf{88.59}\\
DeepSDF & 1 & 0.62 & 3.06 & 2.79 & 2.16 & 47.78\\
DGCI & 1 & 0.46 & 1.51 & 2.26 & 1.41 & 27.97\\
HiBranch & 4 & \textbf{7.69} & \textbf{7.53} & \textbf{7.78} & \textbf{7.67} & 83.34\\
\midrule
GT topology$^\dagger$ & 4 & 9.76 & 9.92 & 10.51 & 10.06 & 86.33\\
\bottomrule\end{tabular*}
\end{minipage}

\end{minipage}
\end{figure*}

\paragraph{Attribute response.}
Figure~\ref{fig:control}(b) shows paired changes in root radius, tortuosity, and angle, measured from geometric codes. Across finite Test pairs (Fig.~\ref{fig:control}(c)), these attributes closely follow their targets, while length is more dispersed. Rendered-mask errors are evaluated separately in Table~\ref{tab:control}a: direct guidance improves size and length most, with normalized Test size error decreasing from 1.353 to 0.697. Code-space and mask attributes differ: guidance measures curves/scales, while mask evaluation re-extracts the decoded skeleton, whose surface, connectivity, and root can change. Table~\ref{tab:control} reports each arm over its finite measurements, not a common intersection.

\paragraph{Selection after rendering.}
A separate protocol minimizes target error over eight rendered candidates per method. HiBranch attains lower root-radius and tortuosity errors than VesselTok and similar angle accuracy, while VesselTok performs better on size and length (Table~\ref{tab:control}a). Guidance modifies sampling; selection ranks rendered masks.

\subsection{Subtree recovery and observation preservation}\label{sec:completion}
\paragraph{Known-interface setting.}
Given observed masks and known interfaces, HiBranch infers missing topology/geometry at three removed-leaf tiers. HiBranch averages four candidate scores per input before cohort aggregation, without reference-based selection; baselines use one output. DeepSDF/DGCI additionally receive the synthetic missing-region exclusion mask; DeepSDF also uses full-reference normalization. Missing-region $F_1$ matches reference missing centerlines to predicted additions within 2\,mm, excluding a two-voxel dilation of the observation. Observed Dice excludes a two-voxel dilation of the missing mask. 

\paragraph{Recovery and preservation.}
HiBranch leads the evaluated baselines in missing-region $F_1$ at all three tiers (Fig.~\ref{fig:completion}(c)), averaging 10.65\% versus retrieval's 8.50\% (Table~\ref{tab:completion}a). It also exceeds retrieval in observed-region Dice. IF-Net has higher observed-region Dice but lower missing-region $F_1$, separating the two objectives. HiBranch retains the highest missing-region $F_1$ on the same 210 DGCI-covered Test inputs (Table~\ref{tab:completion}b), controlling coverage but retaining the stated candidate budgets. The GT-topology diagnostic supplies reference-derived missing-subtree topology while retaining the same geometry/surface sampling and decoding pipeline of Sec.~\ref{sec:conditional}.

\paragraph{Local morphology.}
Figure~\ref{fig:completion}(a,b) shows airway peripheral extensions and coronary continuation, with matched close-ups. Comparators show excess branching, incomplete extensions, or fragmentation. Cases are selected by HiBranch candidate-zero missing-region scores within DGCI-covered inputs, then inspected visually; all methods display candidate zero. Attachment changes despite fixed tokens motivate both recovery and preservation metrics.

\section{Conclusion}
HiBranch uses branch identity to align topology, geometry, and surface codes across encoding, conditioning, and decoding. Reconstruction retains branches while capacity improves surface fidelity. Geometry-fixed generation preserves centerline alignment; topology-fixed generation permits spatial variation. From known interfaces, completion improves recovery and observation preservation over retrieval and achieves higher missing-region $F_1$ than evaluated baselines across missingness tiers.

\paragraph{Limitations and future work.}
HiBranch requires segmented shapes and known completion interfaces. Image-to-shape modeling needs an image encoder robust to weak boundaries, partial-volume effects, and artifacts, with joint image/shape supervision and uncertainty-aware connectivity. These extensions require image-level evaluation.

\noindent\textbf{Code availability.} The HiBranch code is open source and available at \url{https://github.com/JianjunZhu/HiBranch}.
\label{page:lastmain}
\par
\section*{LLM Usage Statement}
\looseness=-1
LLM tools assisted manuscript preparation, experimental analysis, and implementation, including author-reviewed generated code. The authors take full responsibility for all submitted content.\par
{\small\bibliographystyle{ieeenat_fullname}\bibliography{references}}
\clearpage\onecolumn\raggedbottom
\renewcommand{\thesection}{S\arabic{section}}
\renewcommand{\thesubsection}{\thesection.\arabic{subsection}}
\renewcommand{\thefigure}{S\arabic{figure}}
\renewcommand{\thetable}{S\arabic{table}}
\renewcommand{\theequation}{S\arabic{equation}}
\setcounter{section}{0}
\setcounter{subsection}{0}
\setcounter{figure}{0}
\setcounter{table}{0}
\setcounter{equation}{0}
\renewcommand{\theHsection}{supp.\arabic{section}}
\renewcommand{\theHfigure}{supp.\arabic{figure}}
\renewcommand{\theHtable}{supp.\arabic{table}}
\renewcommand{\theHequation}{supp.\arabic{equation}}
\section*{Supplementary Material}
\noindent This supplement supplies the definitions, implementation settings, and additional results needed to read and reproduce the main paper.
\par\medskip
\noindent\textbf{Contents.} S1: data and evaluation; S2: implementation; S3: complete reconstruction comparison; S4: unconditional generation; S5: control measurements; S6: subtree-completion protocol and validation. 
\par\medskip
\section{Data and evaluation protocols}
\label{sec:S1}
\subsection{Data units and annotation targets}
\label{sec:S1_1}
The bank has 6,558 structure records (seven anatomies, 21 source--target entries), not deduplicated patients. Masks retain physical spacing/crop metadata. Quantitative reconstruction uses 1,349 Test records, with 704 Val records for development and configuration selection. HiBranch supports controllable generation across all seven anatomies. Quantitative generation/control comparisons use four primary anatomies (613 Val; 1,177 Test). Completion yields multiple partial observations per structure.

The table reports acquired, curated subsets. ATM$^{\prime}$22 uses public training masks, excluding organizer-removed ATM164; PARSE also uses public training data. TopBrain v1 uses CT arterial labels 1--34 and MR labels 1--42. TopCoW is its parent cohort, not an additional entry~\cite{yang2026topbrain,yang2026topcow}. AirRC uses labels 3/4 for arteries/veins; HiPaS uses the public non-contrast CT subset. ImageCAS retains left/right coronary trees within one record. HVA-CT uses labels 1/2 for portal/hepatic veins in MSD Task08 cases; the original MSD annotations are not counted again~\cite{antonelli2022msd}. TS-Aorta merges aorta, brachiocephalic trunk, and bilateral subclavian, common carotid, and iliac arteries from TotalSegmentator CT v3.0.0. ColonVessels merges nonzero vessel labels separately by phase; these are not registered arterial--venous pairs.
\begin{table}[!htbp]
\centering
\caption*{Data sources and frozen partitions used in this study. Counts denote segmented structure records after curation, rather than unique patients or the full size of each source database. A/V: artery/vein; PV/HV: portal/hepatic vein. CT/MR distinguish the paired TopBrain modalities. Partition rules are detailed in this section.}

\begingroup\small\setlength{\tabcolsep}{3pt}\renewcommand{\arraystretch}{1.07}
\begin{tabular*}{\textwidth}{@{\extracolsep{\fill}}lllrrrrl@{}}
\toprule
Anatomy & Data source / structure & Modality & Total & Train & Val & Test & Partition\\
\midrule
Airway & CrossAir-1K & CT & 988 & 691 & 149 & 148 & Prespecified\\
 & ATM$^{\prime}$22~\cite{zhang2023atm} & CT & 299 & 209 & 30 & 60 & Grouped random\\
\addlinespace[2pt]
Cerebral & COSTA~\cite{mou2024costa} & TOF-MRA & 354 & 257 & 36 & 61 & Official Test\\
 & TopBrain CT--A~\cite{topbrain2026data} & CTA & 25 & 17 & 2 & 6 & Reserved Test\\
 & TopBrain MR--A & TOF-MRA & 24 & 16 & 2 & 6 & Reserved Test\\
\addlinespace[2pt]
Pulmonary & Lung3D-A~\cite{xie2026lung3d} & CT & 799 & 559 & 80 & 160 & Official\\
 & Lung3D-V & CT & 799 & 559 & 80 & 160 & Official\\
 & AirRC-A~\cite{liu2025airrc} & CT & 254 & 178 & 25 & 51 & Reserved Test\\
 & AirRC-V & CT & 254 & 178 & 25 & 51 & Reserved Test\\
 & HiPaS-A~\cite{chu2025hipas} & NCCT & 250 & 175 & 25 & 50 & Grouped random\\
 & HiPaS-V & NCCT & 250 & 175 & 25 & 50 & Grouped random\\
 & PARSE 2022~\cite{luo2023parse} & CTPA & 100 & 70 & 10 & 20 & Grouped random\\
\addlinespace[2pt]
Coronary & ImageCAS~\cite{zeng2023imagecas} & CCTA & 971 & 683 & 96 & 192 & Reserved Test\\
\addlinespace[2pt]
Hepatic & HVM-PV~\cite{xie2026hvm} & CECT & 280 & 146 & 28 & 106 & Center 1 Test\\
 & HVM-HV & CECT & 281 & 148 & 28 & 105 & Center 1 Test\\
 & HVA-CT-PV~\cite{salvi2026hva_paper} & CECT & 61 & 43 & 6 & 12 & Reserved Test\\
 & HVA-CT-HV & CECT & 61 & 43 & 6 & 12 & Reserved Test\\
\addlinespace[2pt]
Aortic & TotalSegmentator (TS-Aorta)~\cite{wasserthal2023total,wasserthal2026data} & CT & 343 & 240 & 34 & 69 & Grouped random\\
 & AVT~\cite{radl2022avt} & CTA & 56 & 39 & 6 & 11 & Reserved Test\\
\addlinespace[2pt]
Mesenteric & ColonVessels-A~\cite{hrubovcak2026colon_paper} & CECT & 50 & 37 & 5 & 8 & Reserved Test\\
 & ColonVessels-V & CECT & 59 & 42 & 6 & 11 & Reserved Test\\
\midrule
\multicolumn{3}{@{}l}{\textbf{7 anatomies / 14 data sources / 21 structure entries}} & \textbf{6,558} & \textbf{4,505} & \textbf{704} & \textbf{1,349} & \\
\bottomrule
\end{tabular*}
\par\vspace{3pt}\begin{minipage}{\textwidth}\footnotesize
NCCT: non-contrast CT; CECT: contrast-enhanced CT; CTA: CT angiography; CCTA/CTPA: coronary/pulmonary CTA; TOF-MRA: time-of-flight MR angiography.
CrossAir-1K uses its prespecified cohort split; Lung3D retains its supplied partition. COSTA retains its official Test partition; HVM holds out Center 1. Reserved Test entries retain previously fixed subject groups; the remaining entries use the recorded grouped random split. All counts refer to the project's frozen partitions, including project-specific partitions of public training subsets.
\end{minipage}
\endgroup
\end{table}

\subsection{Curation and frozen partitions}
\label{sec:S1_2}
\paragraph{Curation.}
The frozen rule uses 26-connected components. Components of at least $\max(100,0.01n_{\max})$ voxels, where $n_{\max}$ is the largest component's voxel count, must retain at least 90\% of foreground. A major component occupies at least 5\% of foreground. Allowed major-component counts are: one for airway, portal vein, and aortic entries; 1--3 for cerebral arteries; 1--2 for pulmonary arteries; 1--4 for pulmonary/hepatic veins; exactly two for ImageCAS; and 1--7 / 1--3 for mesenteric arteries/veins. These shape-selection rules exclude 35 of 6,593 candidate records.

\paragraph{Partitions.}
Assignments are grouped within source families; paired artery/vein and CT/MR targets remain together even if one mask is excluded. CrossAir-1K uses its prespecified cohort split; Lung3D retains supplied partitions; COSTA retains official Test labels and stratifies development draws by center. HVM holds out Center 1 and uses Center 2 for Train/Val. AirRC, ImageCAS, HVA-CT, AVT, TopBrain, and ColonVessels retain previously reserved Test groups (seed 20260924); TopBrain inherits its parent TopCoW reservation. ATM$^{\prime}$22, HiPaS, PARSE, and TS-Aorta draw approximately 20\% for Test (seed 20260925). The 70 ATM$^{\prime}$22 cases inspected in earlier development are ineligible for Test. Other development subsets use approximately 10\% of source-family groups; rounding and later exclusions explain nonexact ratios.

Draws sort groups and use NumPy's default generator with the seed plus a source-key CRC32. The three-way convention maps earlier $T/S/G/\mathrm{test}$ manifests to $\mathrm{Train}=T\cup S$, $\mathrm{Val}=G$, and $\mathrm{Test}=\mathrm{test}$ without changing membership. Checks establish per-entry disjointness and within-family consistency, not independence across databases: ATM$^{\prime}$22 and AirRC include shared CT acquisitions with different targets. Exact memberships and checksums remain in the frozen manifests.

\subsection{Aggregation and reconstruction metrics}
\label{sec:S1_3}
For metric $m_{d,j}$ of case $j$ in source--target entry $d$, the aggregate $J(m)$ over $D$ entries is
\begin{equation}
 J(m)=\frac{1}{D}\sum_{d=1}^{D}\operatorname{median}_{j\in d}m_{d,j}.
\end{equation}
The full reconstruction comparison has $D=21$. Generation and attribute control instead average anatomy-level scores equally over four primary anatomies. Nonfinite measurements retain explicit denominators and are not replaced by zero.

For reference/prediction masks $L,P$ and skeletons $S_L,S_P$, DSC measures mask overlap; $|\cdot|$ denotes set cardinality. clDice is the harmonic mean of centerline precision $|S_P\cap L|/|S_P|$ and sensitivity $|S_L\cap P|/|S_L|$~\cite{shit2021cldice}. Tree-length detection measures reference-skeleton coverage; branch detection counts reference branches with at least 80\% skeleton coverage under the frozen parser. Predictions are evaluated without connected-component filtering. S3 specifies fixed checkpoints, configurations, and per-instance fitting rules. S3--S6 record qualitative selection separately from full-cohort statistics.

\FloatBarrier\section{Method and implementation details}
\label{sec:S2}
\subsection{Topology, relative geometry, and supports}
\label{sec:S2_1}
Structure extraction contracts degree-two chains in a 26-neighbor skeleton, optionally subdivides long paths by arc length, and orders branches parent before child. It stores child counts, extra endpoint pairs, and an 18-scalar root-pose/grid header.

For branch $b$, let $\vect P_{b,j}\in\mathbb R^3$ be its four control points, $j=0,\ldots,3$, and $t\in[0,1]$ the proximal-to-distal curve parameter. The geometric basis weights $\beta^G_j(t)$ use the implemented convention
\begin{equation}
 \gamma_b(t)=\sum_{j=0}^{3}\beta^{G}_{j}(t)\vect P_{b,j},\qquad
 \beta^{G}_{j}(t)=\binom{3}{j}t^{3-j}(1-t)^j.
\end{equation}
Thus $t=0$ is the proximal control point $\vect P_{b,3}$ and $t=1$ is the distal point $\vect P_{b,0}$. A nonroot branch shares its proximal point with the reconstructed distal point of parent $\pi(b)$:
\begin{equation}
 \widehat{\vect P}_{b,3}=\widehat{\vect P}_{\pi(b),0},\qquad
 \widehat{\vect P}_{b,j}=\widehat{\vect P}_{b,j+1}+s_b\vect\delta_{b,j},\quad j=2,1,0.
\end{equation}
A hat denotes a reconstructed control point; $\vect\delta_{b,j}\in\mathbb R^3$ is the dimensionless offset from control point $j+1$ to $j$, and $\pi(b)$ is the parent branch. The recurrence attaches the child at its parent endpoint and reconstructs its remaining points. Offsets use training statistics by anatomy/root status and the recursively reconstructed parent coordinate. $s_b$ is the median radius evaluated along the fitted branch profile; the neural field represents taper and noncircular variation.

Supports sample the decoded curve at approximately one branch scale in arc length, with a 200-point dense curve discretization used for placement. Their radii are $R_i=3s_{b(i)}$. Junction supports average the centers and radii of incident branches' terminal support samples without additional codes. Reconstruction retains extra graph connections; the generative prior samples one or more rooted trees.

\subsection{Surface encoder and coefficient expansion}
\label{sec:S2_2}
Each branch support samples eight rings at $\{0.25,0.5,0.75,1,1.25,1.5,2,2.5\}r_i$ ($r_i=R_i/3$), 16 angles per ring, 16 axial locations, and the center. Distances are normalized by $r_i$ and clipped to $[-3,3]$. Kernel-three circular convolutions produce 1,024 features projected to width 192, alongside 36 scalar/geometric features mapped to that width. Four eight-neighbor message layers precede branch-mean pooling and an MLP (Table~\ref{tab:S2_network}).

The seven edge features are radius-normalized relative displacement, its norm, log radius ratio, same-branch membership, and parameter difference. Layers aggregate mean/max messages with residual updates and normalization. Expansion injects branch codes before and after message passing; junction code inputs are zero, retaining learned biases.

Each branch head produces four width-eight coefficients. Unlike the geometric convention above, their interpolation uses the standard Bernstein ordering
\begin{equation}
 B_{j,3}(t)=\binom{3}{j}t^j(1-t)^{3-j},\qquad
 \operatorname{interp}_i(Z^{\rm s},Z^{\rm j})=\sum_{j=0}^{3}B_{j,3}(t_i)Z^{\rm s}_{b(i),j}
\end{equation}
for branch supports, with the corresponding junction coefficient for a junction support. Here $i$ indexes supports, $b(i)$ identifies the branch, and $t_i$ is its curve coordinate. The arrays $Z^{\rm s},Z^{\rm j}$ store eight-dimensional branch and junction coefficients; $\operatorname{interp}_i$ is the main paper's interpolation/selection operator $\mathcal I_i$. The bases $\beta^G_j$ and $B_{j,3}$ index geometric control points and latent coefficients, respectively, with different orderings. The geometry prior uses normalized position, log radius, and tangent (seven features; SiLU). The local SDF takes eight latent channels and three coordinates. Blending queries up to eight supports, drops weights $\leq10^{-12}$, and uses $\varepsilon=10^{-12}$ to stabilize the denominator. Unsupported queries are background; the blended field need not have unit gradient.

\begin{table}[!htbp]
\centering\small
\caption{Implementation settings verified for the B4 representation and the base geometry/surface generator. Other representation capacities are trained separately.}
\label{tab:S2_network}
\begin{tabular}{p{2.4in}p{4.1in}}
\toprule Component & Setting\\\midrule
Surface encoder & Circular convolution $8\rightarrow64\rightarrow64$; width 192; four spatial-neighbor layers; branch pooling\\
Expansion & Width 192; four spatial-neighbor layers; four coefficients per branch, eight latent channels\\
Local readout & Geometry prior $7\rightarrow128\rightarrow128\rightarrow128\rightarrow8$; local SDF $11\rightarrow128\rightarrow128\rightarrow1$\\
B4 shared parameters & Encoder: 1,226,436; expansion: 1,129,168; readout: 53,257; total: 2,408,861\\
Surface training & 150,000 steps; batch four; AdamW, zero weight decay; learning rate $3\times10^{-4}$; readout at one tenth of this rate\\
Sampling per training shape & 8,192 shell points; 2,048 off-surface points; 16,384 surface-layer voxels\\
Training schedule & 1,000-step warmup; cosine decay; gradient norm clipping at one; dataset-size sampling temperature 0.5\\
Code refinement & Two rounds of 275 Adam steps; learning rate $3\times10^{-3}$ decaying to zero per round; fixed structure and network weights\\
Topology conditioning encoder & Four layers; width 256; four attention heads\\
Content denoiser & 12 layers; width 384; eight attention heads; self-conditioning; geometry-consistency weight 0.03\\
Sampling & 50 DDIM steps; $\eta_{\rm DDIM}=1$; task-specific frozen guidance and candidate rules\\
\bottomrule
\end{tabular}
\end{table}

\subsection{Training loss and instance-size accounting}
\label{sec:S2_3}
Readout pretraining uses 150,000 steps, batch four, network learning rate $10^{-3}$ and local-code learning rate $10^{-2}$. Encoder/expansion training then fine-tunes it as in Table~\ref{tab:S2_network}; reconstruction refines only the instance codes. Both training stages use seed zero.

Let $y$ be signed distance (positive outside), $\sigma\in\{-1,+1\}$ the inside/outside sign, $h$ the reference voxel scale, and $\mu=0.25$ the dimensionless sign-margin coefficient. Here $\sigma$ is a sign label, distinct from the diffusion noise scale $\sigma_\tau$ below. Using the main-paper notation, the data terms are
\begin{align}
 L_{\rm dist}&=\E_{\mathcal Q}|\varphi_\theta(\vect q)-y|,&
 L_{\rm sign}&=\E_{\mathcal Q}[\min(|y|,\mu h)-\operatorname{sgn}(y)\varphi_\theta(\vect q)]_+,\\
 L_{\rm far}&=\E_{\mathcal O}[2h-\sigma\varphi_\theta(\vect q)]_+,&
 L_{\rm ctr}&=\E_i[\varphi_\theta(\vect C_i)+R_i/6]_+,\\
 L_{\rm vox}&=\E_{\mathcal V}[\mu h-\sigma\varphi_\theta(\vect q)]_+.
\end{align}
The sets $\mathcal Q,\mathcal O,\mathcal V$ contain near-surface, off-surface, and surface-layer voxel samples. The operator $\mathbb E$ denotes a sample average over its indicated set; $\mathbb E_i$ averages support centers. The query is $\vect q$, $\varphi_\theta$ is the decoded signed field, $\operatorname{sgn}$ extracts a sign, and $[u]_+=\max(u,0)$. The hinge terms enforce the indicated inside/outside margins; $\vect C_i,R_i$ are support centers and radii. Main Eq. (6) uses $\lambda_s=\lambda_c=1$ and $\lambda_z=10^{-3}$. The center margin is $R_i/6=r_i/2$. Refinement updates only $C$ and adds misclassified voxels to supervision at each round.

For $n_b$ branches, $n_r$ roots, and $n_\ell$ extra edges, the case-specific scalar budget is
\begin{equation}
 |\theta|=18+(n_b+2n_\ell)+(9n_b+3n_r)+n_b+k_cn_b
 =18+(11+k_c)n_b+3n_r+2n_\ell.
\end{equation}
Here $|\theta|$ counts stored scalar entries, not a vector norm. The terms count the 18-entry header, topology, curve offsets/root positions, branch scales, and $k_c$ surface-code entries per branch, respectively. Topology integers count as one scalar; shared weights and anatomy identifiers are excluded. This is not an entropy-coded byte rate or full deployment footprint. Generative tokens allocate 12 geometric slots plus scale and surface code, with unused nonroot slots masked, so token width and effective stored scalar count differ.

\subsection{Diffusion training objective}
\label{sec:S2_4}
Let $X_0$ collect transformed and standardized geometric offsets, log scales, and surface codes. Forward noising~\cite{ho2020ddpm} uses $X_\tau=\alpha_\tau X_0+\sigma_\tau\epsilon$, with $\epsilon\sim\mathcal N(0,I)$ and $\alpha_\tau^2+\sigma_\tau^2=1$. Here $\tau$ is a diffusion step, $\alpha_\tau,\sigma_\tau$ scale signal and noise, and $I$ is the identity covariance. The Transformer predicts velocity $v_\tau=\alpha_\tau\epsilon-\sigma_\tau X_0$~\cite{salimans2022progressive}, trained with
\begin{equation}
 \mathcal L_D=\E\left[\frac{\|W\odot(\widehat v_\tau-v_\tau)\|_F^2}{\|W\|_1}\right]+\lambda_{\rm geo}\mathcal L_{\rm geo}.
 \label{eq:diffusion_loss}
\end{equation}
Here $\widehat v_\tau$ is the predicted velocity, $v_\tau$ its target, $\odot$ denotes elementwise multiplication, $\|\cdot\|_F$ is the Frobenius norm, and $\|W\|_1$ counts selected entries. The expectation averages training examples, sampled diffusion steps, and noise. The binary mask $W$ selects valid predicted dimensions, excluding padding and dimensions withheld from prediction in geometry-known training. The weight $\lambda_{\rm geo}$ balances velocity fitting and the geometry-consistency loss $\mathcal L_{\rm geo}$. The index $j$ below labels trees in a batch, independently of the coefficient index above. For tree $j$, let $J_j$ be the Jacobian of decoded control points with respect to valid standardized geometry/scale entries at the clean state $X_0$, $e_j=\widehat v_j-v_j$ on those entries, and $\|u\|_{\omega_j}^2=\sum_b\omega_{jb}\|u_b\|_F^2$. Here $u_b$ is the control-point displacement block for branch $b$, and $\omega_{jb}$ its weight within tree $j$, distinct from the local decoder parameters $\omega$. Branch weights are proportional to $s_b\sqrt{1+\text{descendants}(b)}$ and normalized to mean one. The implemented term is
\begin{equation}
 \mathcal L_{\rm geo}=\frac1B\sum_{j\in\mathcal J}
 \frac{\min(\mathrm{SNR}_j,5)}{\mathrm{SNR}_j+1}
 \frac{\|J_je_j\|_{\omega_j}^2}{\max\{n_{g,j}N_j,10^{-12}n_{g,j}\}},\qquad
 N_j=\frac{1}{2n_{g,j}}\sum_{r=1}^{2}\|J_j\epsilon_{jr}\|_{\omega_j}^2.
\end{equation}
Here $B$ is batch size, $n_{g,j}$ counts valid geometric entries, and $\epsilon_{jr}\sim\mathcal N(0,I)$ are two geometry-only probes indexed by $r$. The signal-to-noise ratio is $\mathrm{SNR}_j=\alpha_{\tau_j}^2/\sigma_{\tau_j}^2$ at tree $j$'s sampled step. The estimate $N_j$ normalizes squared control-point sensitivity per valid geometry entry; its gradients are detached. Thus $J_je_j$ measures the linearized geometric effect of the velocity error, normalized for scale and weighted by noise level. $\mathcal J$ excludes geometry-known examples and requires $\mathrm{SNR}\geq1$. The coefficient $\lambda_{\rm geo}$ increases linearly to 0.03 over 2,000 updates. DDIM sampling~\cite{song2021ddim} recovers tokens for the shared implicit decoder. Task-specific sampler configurations use this common representation without requiring identical guidance rules.

The corrected content model (TA03$^\prime$) uses AdamW with momentum-decay coefficients $\beta=(0.9,0.95)$, learning rate $3\times10^{-4}$, weight decay 0.05 (zero for one-dimensional parameters and structural embeddings), 500-step warmup and cosine decay; batches contain at most 24,000 tokens. Dropout and dataset-condition dropout are 0.1, self-conditioning probability is 0.5, and EMA decay is 0.9999. Training allows 40,000 updates, evaluates the training-internal selection set every 2,000, and stops after five non-improvements. The reported checkpoint is the EMA model at step 10,000. The cosine schedule has 1,000 noise levels and offset 0.008; inference uses 50 DDIM steps and $\eta_{\rm DDIM}=1$. The DDIM stochasticity parameter $\eta_{\rm DDIM}$ is distinct from geometry-prior weights $\eta$ in the main paper.

\subsection{Generative and conditional interfaces}
\label{sec:S2_5}
The topology prior recursively samples leaf budgets and main/side branching modes with a two-layer width-128 model. Adam uses batches of 8,192 events and cosine learning rates from $2\times10^{-3}$ to $2\times10^{-5}$ for at most 200 epochs. Selection minimizes training-internal held-out negative log-likelihood, with patience 20; sampling temperature is one. The selected root-pose family uses von Mises--Fisher directions (one to four components, training BIC) and Gaussian positions (covariance ridge $1\,\mathrm{mm}^2$); family selection uses the internal holdout. Geometric offsets undergo an asinh transform, followed by training-statistic standardization alongside log scale and surface codes. The denoiser attends to valid tokens, conditioned on topology, structural addresses, pose, anatomy/dataset, and diffusion time, without an instance-level global VAE latent.

Known-code conditioning follows main Eq. (8): $M$ selects known entries, $X^{\rm obs}$ supplies their clean normalized values, and the same Gaussian draw $\epsilon^{\rm obs}$ is used across steps. Geometry-fixed sampling additionally uses the dedicated known-geometry pathway (training probability 0.1). For normalized attribute residual $\vect e=(\vect h(\widehat X_0)-\vect h^\star)\oslash\vect s_h$, let $J=\partial\vect e/\partial\widehat X_{0,G}$ over valid geometric/scale dimensions. Guidance computes $\Delta X_G=-\gamma J^\top(JJ^\top+\lambda I)^{-1}\vect e$, clips each component, and restores known dimensions. Here $\widehat X_0$ is the denoiser's clean-state estimate, $\vect h$ maps it to attributes, $\vect h^\star$ contains targets, and $\vect s_h$ contains training-pool attribute standard deviations. The operator $\oslash$ divides elementwise. The subscript $G$ selects geometry/scale entries; $J$ is the attribute-residual Jacobian, $\gamma$ the guidance step size, $\lambda$ the damping coefficient, and $I$ the identity matrix. Transpose is denoted by $\top$. The update $\Delta X_G$ reduces the linearized target residual. The Jacobian includes attribute standardization and holds the size-measurement segment weights constant during differentiation. For $d_h$ requested attributes, $\lambda=10^{-8}\max\{\operatorname{tr}(JJ^\top),10^{-30}\}/d_h$, with an additional $10^{-30}I$ for numerical stability; $\operatorname{tr}$ denotes matrix trace. The scalar $\gamma$ here is unrelated to the branch curve $\gamma_b$. Each component is capped at 0.5 in standardized coordinates. Single-attribute steps use $\gamma=0.3,1,0.1,1,1$ for size, root radius, length, tortuosity, and angle, respectively, at every denoising step. Surface codes receive no direct attribute update. The rendering grid metadata follow the frozen training-donor protocol rather than a target case's unknown shape.

The shared base sampler uses geometric-guidance weight 12; airway, pulmonary, and hepatic sampling use geodesic settings $m=3$, $\kappa=10$, and 12 curve points per branch, while the other anatomies use the frozen exclusion penalty. Here $m$ multiplies the sum of branch radii to set a Euclidean separation margin; $\kappa$ multiplies the same radius sum to exclude geodesically nearby point pairs from the penalty. G12$^\prime$ adds root-chord constraints and rule-based selection: coronary layout weight ten with 16 candidates; other primary anatomies use four. Frozen training-derived rules accept a candidate, or minimize violation if all fail, without Test-shape matching. Control uses G9-1a$^\prime$; completion uses its frozen topology-conditioned chain. These task recipes are not controlled ablations or multi-seed estimates.

\FloatBarrier\section{Complete reconstruction comparison}
\label{sec:S3}
\subsection{Capacity and checkpoint selection}
\label{sec:S3_1}
Table~\ref{tab:S3_full} reports 44 Test configurations (1,349 structures). Main Fig. 3 plots 41, including project DeepSDF/OccNet sweeps and five pseudo-radius VesselTok settings. Table~\ref{tab:S3_val_refs} retains five Val-only comparisons and one archived fitting diagnostic. MedVAE connections are visual guides. B$k$ denotes per-branch code budget $k_c=k$.

Filled references are HiBranch B4 (generation capacity), VAEsselSparse r8/c2, COIN L5W30 (middle paper budget), TrIND L5D128, project DeepSDF/OccNet z256, VesselTok l4, DGCI D128, MedVAE 8$\times$ pretrained, INR w32 (calibration setting), and the explicit reference. Other capacities are open.

All HiBranch capacities use surface step 150,000 and 550-step refinement. Primary VAEsselSparse uses step 56,000. COIN selects by late-fitting per-instance PSNR. TrIND uses 6,000 updates and final saved index 5,500 (5,501 updates). Project DeepSDF fits latents for 800 steps (z64--z2048) or 8,000 (z4096/refit), and project OccNet for 2,000. Official DeepSDF uses epoch 2,000 and 800 latent-fit steps, and official OccNet final update 426,923. VesselTok uses training-internal 32-case clDice selection (epoch 3,000). DGCI uses final anatomy-specific weights and 5,000 latent-fit steps. MedVAE uses released or fine-tuned weights, and INR step 15,000. Geometric references have no learned checkpoint.

VAEsselSparse rows are project reimplementations with labeled adaptations. Graph-occupancy and true-lumen targets remain distinct. Each case/setting contributes one completed frozen-protocol result, evaluated at full resolution.

\begingroup\small\setlength{\tabcolsep}{4pt}
\begin{longtable}{llrrrrr}
\caption{Test reconstruction across 44 configurations on 1,349 structures. Scores (\%) average the 21 within-entry medians equally. $\star$ identifies validation-selected settings used in main Fig.~4.}\label{tab:S3_full}\\
\toprule Method / implementation & Configuration & Case params. & DSC & clDice & TD & BD\\\midrule\endfirsthead
\multicolumn{7}{l}{\small\textit{Continued Test reconstruction comparison on 1,349 structures.}}\\\toprule Method / implementation & Configuration & Case params. & DSC & clDice & TD & BD\\\midrule\endhead
\midrule\multicolumn{7}{r}{\small Continued on next page}\\\endfoot\bottomrule\endlastfoot
HiBranch & B2 & 5,344 & 88.69 & 98.51 & 98.73 & 99.27 \\
HiBranch & B4 & 6,158 & 90.20 & 98.64 & 98.91 & 99.46 \\
HiBranch & B8 & 7,786 & 91.63 & 98.76 & 99.09 & 99.58 \\
HiBranch$^\star$ & B16 & 11,043 & 93.13 & 98.98 & 99.29 & 99.74 \\
VAEsselSparse$^\star$ & r8 c2 / 56,000 steps & 27,774 & 93.88 & 96.55 & 94.84 & 88.76 \\
VAEsselSparse (adapted) & r16 c1 / 49,075 steps & 6,001 & 79.11 & 77.31 & 72.17 & 56.99 \\
VAEsselSparse (adapted) & r16 c2 / 56,000 steps & 7,500 & 86.97 & 87.79 & 84.94 & 73.03 \\
VAEsselSparse (adapted) & r16 c4 / 56,000 steps & 10,497 & 91.61 & 94.13 & 92.54 & 84.44 \\
COIN & L5W20 / fp32 & 1,784 & 82.01 & 66.38 & 54.15 & 44.50 \\
COIN & L5W30 / fp32 & 3,874 & 87.11 & 80.15 & 69.91 & 58.40 \\
COIN$^\star$ & L10W28 / fp32 & 7,452 & 87.40 & 82.98 & 74.15 & 62.09 \\
TrIND (paper)$^\star$ & L5D128 & 165,771 & 71.94 & 73.78 & 82.83 & 70.61 \\
TrIND (adapted) & L5D54 & 29,981 & 61.26 & 59.95 & 76.20 & 62.90 \\
TrIND (adapted) & L1D64 & 8,651 & 48.62 & 45.59 & 62.45 & 49.13 \\
TrIND (adapted) & L1D48 & 4,955 & 46.63 & 43.48 & 61.17 & 47.98 \\
TrIND (adapted) & L1D32 & 2,283 & 42.39 & 39.40 & 56.61 & 44.71 \\
DeepSDF (official) & z256 & 266 & 42.26 & 39.22 & 56.99 & 46.61 \\
DeepSDF (custom) & z64 & 70 & 35.78 & 12.74 & 9.13 & 6.15 \\
DeepSDF (custom) & z256 & 262 & 49.31 & 19.30 & 15.41 & 10.29 \\
DeepSDF (custom) & z1024 & 1,030 & 55.10 & 25.54 & 19.88 & 14.11 \\
DeepSDF (custom) & z2048 & 2,054 & 54.63 & 25.13 & 19.53 & 13.80 \\
DeepSDF (custom)$^\star$ & z4096 / refit & 4,102 & 57.17 & 26.42 & 20.77 & 15.08 \\
OccNet (official) & z512 & 522 & 41.89 & 21.83 & 16.84 & 11.63 \\
OccNet (custom) & z64 & 70 & 20.78 & 7.86 & 6.08 & 2.24 \\
OccNet (custom) & z256 & 262 & 39.25 & 15.19 & 12.15 & 7.28 \\
OccNet (custom)$^\star$ & z1024 & 1,030 & 46.83 & 19.43 & 15.60 & 10.09 \\
VesselTok (paper) & l4 / pseudo-radius & 2,058 & 38.56 & 83.07 & 94.15 & 88.44 \\
VesselTok (capacity) & l1 / pseudo-radius & 522 & 8.74 & 10.11 & 34.34 & 22.34 \\
VesselTok (capacity) & l2 / pseudo-radius & 1,034 & 10.32 & 12.26 & 33.33 & 19.64 \\
VesselTok (capacity) & l8 / pseudo-radius & 4,106 & 41.03 & 90.12 & 95.96 & 92.33 \\
VesselTok (capacity) & l16 / pseudo-radius & 8,202 & 41.08 & 90.60 & 96.59 & 93.43 \\
DGCI & 128D / corrected & 135 & 25.16 & 17.20 & 20.79 & 10.11 \\
DGCI & 1152D / corrected & 1,159 & 24.76 & 20.57 & 38.30 & 19.51 \\
DGCI & 2304D / corrected & 2,311 & 25.24 & 21.02 & 38.53 & 19.87 \\
DGCI$^\star$ & 2880D / corrected & 2,887 & 25.37 & 21.58 & 39.05 & 20.22 \\
DGCI & 3072D / corrected & 3,079 & 24.64 & 21.53 & 39.61 & 20.55 \\
MedVAE$^\star$ & 4x / ft & 267,817 & 84.61 & 86.66 & 86.75 & 78.57 \\
MedVAE & 4x / pre & 267,817 & 83.86 & 86.47 & 85.48 & 76.79 \\
MedVAE & 8x / pre & 33,480 & 64.04 & 55.19 & 49.46 & 35.11 \\
Per-case INR (custom) & w24 / fp32 & 4,924 & 86.62 & 76.29 & 74.73 & 63.39 \\
Per-case INR (custom) & w32 / fp32 & 7,332 & 89.60 & 82.09 & 79.25 & 67.55 \\
Per-case INR (custom) & w48 / fp32 & 13,300 & 91.90 & 87.66 & 84.36 & 73.73 \\
Per-case INR (custom)$^\star$ & w64 / fp32 & 20,804 & 92.77 & 89.63 & 86.72 & 76.82 \\
Centerline + radius$^\star$ & 14 scalars / branch & 6,220 & 77.85 & 96.31 & 96.16 & 96.76 \\
\end{longtable}\endgroup

\begingroup\small\setlength{\tabcolsep}{4pt}
\begin{longtable}{llrrrrr}
\caption{Validation references and an archived fitting diagnostic on 704 structures. $\star$ identifies the qualitative setting used in main Fig.~4.}\label{tab:S3_val_refs}\\
\toprule Method / implementation & Configuration & Case params. & DSC & clDice & TD & BD\\\midrule
COIN & L5W20 / fp16 & 1,784 & 82.19 & 66.67 & 54.41 & 45.48 \\
COIN & L5W30 / fp16 & 3,874 & 87.04 & 79.91 & 69.64 & 58.68 \\
COIN & L10W28 / fp16 & 7,452 & 87.26 & 82.75 & 73.86 & 62.28 \\
Input centerline tube & fixed pseudo-radius & -- & 43.82 & 97.90 & 99.34 & 99.87 \\
VesselTok (adapted)$^\star$ & b02 / true radius & 2,058 & 67.77 & 74.50 & 69.62 & 56.78 \\
\midrule
\multicolumn{7}{l}{\textit{Archived direct-coefficient fitting diagnostic}}\\
HiBranch direct fit & R12n-s / direct fit & 19,001 & 94.74 & 98.57 & 99.34 & 99.68 \\
\bottomrule\end{longtable}\endgroup

\subsection{Selection and error visualization in main Fig. 4}
\label{sec:S3_2}
Stars in Tables~\ref{tab:S3_full} and~\ref{tab:S3_val_refs} mark 11 configurations for main Fig. 4, selected by each implementation's highest Val DSC and fixed across anatomies. HiBranch uses B16 here and B4 for generation. VesselTok uses true-radius b02 (67.77 Val DSC), while main Fig. 3 uses pseudo-radius targets.

Within each anatomy, the three highest-Val-DSC HiBranch B16 cases with verified orientation are inspected for clear branching. This post-hoc selection excludes comparator scores and does not estimate mean performance.

Prediction/reference masks $P,L$ give gray $P\cap L$, red $P\setminus L$ (FP), and blue $L\setminus P$ (FN), checked against case DSC. Stored predictions share cameras, physical scales, and rendering settings.

\paragraph{Archived fitting diagnostic.}
The diagnostic row in Table~\ref{tab:S3_val_refs} fits branch/junction coefficients on R12n-s geometry with a frozen pretrained readout (1,500 initial steps and two 1,000-step misclassification-mining rounds). Scores aggregate 704 Val records equally by entry. Scalar counts include structure and coefficient-order metadata. This parameterization predates the corrected branch-order view and differs from B4/B16 bottleneck codes. Excluded from the capacity curve, it provides neither a generative setting nor a strict upper bound.

\FloatBarrier\section{Unconditional generation}
\label{sec:S4}
\subsection{Metrics and evaluated coverage}
\label{sec:S4_1}
Unconditional generation here specifies anatomy class but no target instance. OccNet, TrIND, VesselTok, and HiBranch are compared on airway, pulmonary, coronary, and hepatic structures. The HiBranch primary arm is G12$^\prime$; cerebral, aortic, and mesenteric illustrations retain G9-1a$^\prime$. VesselGPT~\cite{feldman2025vesselgpt} uses its frozen root-conditioned coronary/aorta protocol and is compared separately on matched coverage. These task configurations are specified in Secs. S2.4--S2.5.

Each structure supplies 2,048 arc-length-weighted centerline points in physical coordinates. Let $X,Y$ denote two such point sets and $d(X,Y)$ their symmetric mean nearest-neighbor distance in millimeters. For reference collection $\mathcal R$ with members $R$ and generated collection $\mathcal G$ with members $G$,
\begin{align}
 \operatorname{MMD}(\mathcal R,\mathcal G)&=\frac{1}{|\mathcal R|}\sum_{R\in\mathcal R}\min_{G\in\mathcal G}d(R,G),\\
 \operatorname{COV}(\mathcal R,\mathcal G)&=\frac{|\{\argmin_{R\in\mathcal R}d(R,G):G\in\mathcal G\}|}{|\mathcal R|}.
\end{align}
MMD means minimum matching distance. COV is the fraction of distinct references selected as nearest neighbors by generated shapes, reported as a percentage; $|\cdot|$ counts set members. P1a is real/generated one-nearest-neighbor classification accuracy, excluding self-matches; $\Delta_{\rm P1a}$ averages $|\mathrm{P1a}-50|$ across anatomies, in percentage points. Distribution scores use measurable outputs, so each table also retains valid/planned counts. Missing measurements are not zero-imputed. Valid counts differ between methods; COV and nearest-neighbor scores therefore describe each available output set, not equal-sized valid subsets.

\begin{figure}[!htbp]
\centering\includegraphics[width=\textwidth]{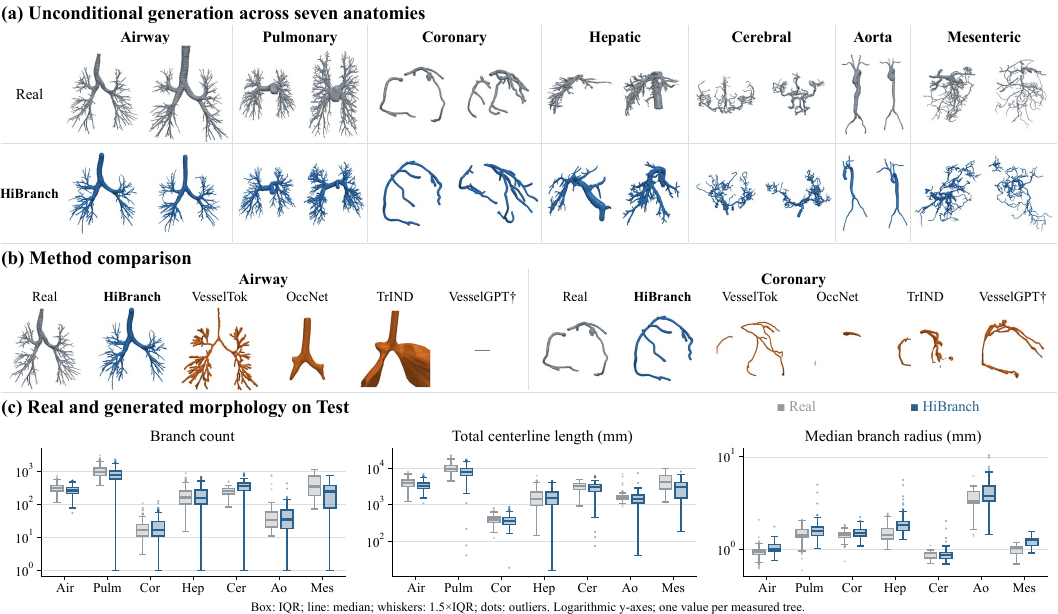}
\caption{\textbf{Unconditional generation: anatomical variety and morphological distributions.} (a) Two real references above two independent HiBranch examples per anatomy. (b) Airway and coronary method comparisons. Illustrations are selected for anatomical clarity. Each anatomy shares one physical scale and anterior view across (a) and (b). Real references are unpaired. $^\dagger$VesselGPT uses root conditioning on coronary/aorta only; a dash marks unevaluated coverage. (c) Case-level distributions from the full Test roster, using 1,349 real and 1,345 measurable HiBranch structures. Branch count, total centerline length, and median branch radius are computed by the same measurement pipeline. S4 defines the measurements, coverage, and sampler arms.}
\label{fig:generation}
\end{figure}

\begin{table}[!htbp]
\centering\small
\caption{\textbf{Unconditional anatomical generation on validation and test.} Equal means over four primary anatomies. MMD is minimum matching distance under physical centerline Chamfer distance (mm); COV is coverage (\%). $\Delta_{\rm P1a}$ is mean absolute deviation from 50\% one-nearest-neighbor classification accuracy (percentage points). $n/N$ counts valid/planned samples. Bold marks the best aggregate in each column.}
\label{tab:generation}
\begin{tabular*}{\linewidth}{@{\extracolsep{\fill}}lrrrrrrrr@{}}
\toprule
&\multicolumn{4}{c}{Validation}&\multicolumn{4}{c}{Test}\\
\cmidrule(lr){2-5}\cmidrule(lr){6-9}
Method & MMD $\downarrow$ & COV $\uparrow$ & $\Delta_{\rm P1a}\downarrow$ & $n/N$ & MMD $\downarrow$ & COV $\uparrow$ & $\Delta_{\rm P1a}\downarrow$ & $n/N$ \\
\midrule
OccNet & 18.09 & 5.01 & 49.62 & 605/613 & 17.51 & 3.98 & 49.47 & 1136/1177 \\
TrIND & 12.86 & 15.78 & 42.46 & 92/613 & 11.71 & 10.91 & 45.16 & 188/1177 \\
VesselTok & \textbf{8.34} & 45.59 & 17.27 & 610/613 & \textbf{7.89} & 40.79 & 19.47 & 1172/1177 \\
HiBranch & 10.21 & \textbf{48.00} & \textbf{13.45} & 613/613 & 9.65 & \textbf{45.64} & \textbf{17.22} & 1176/1177 \\
\bottomrule
\end{tabular*}

\end{table}

HiBranch has higher Test COV (45.64\% versus 40.79\%) and smaller $\Delta_{\rm P1a}$ (17.22 versus 19.47) than VesselTok; Validation has the same ordering. VesselTok has lower MMD on both splits. Table~\ref{tab:S4_matched} preserves the separate two-anatomy comparison, whose coverage and sampler arms differ from the four-anatomy aggregate.
\begin{table}[!htbp]
\centering\small
\caption{Matched coronary/aorta generation. Equal two-anatomy means; units match Table~\ref{tab:generation}. HiBranch combines G12$^\prime$ coronary and G9-1a$^\prime$ aorta.}
\label{tab:S4_matched}
\begin{tabular*}{\linewidth}{@{\extracolsep{\fill}}llrrrr@{}}
\toprule
Method & Split & MMD $\downarrow$ & COV $\uparrow$ & $\Delta_{\rm P1a}\downarrow$ & $n/N$ \\
\midrule
OccNet & Val & 25.74 & 3.33 & 48.49 & 136/136 \\
OccNet & Test & 23.44 & 5.42 & 50.00 & 272/272 \\
TrIND & Val & 16.24 & 34.27 & 40.99 & 55/136 \\
TrIND & Test & 13.77 & 24.32 & 44.01 & 110/272 \\
VesselTok & Val & 10.78 & 44.79 & 11.88 & 128/136 \\
VesselTok & Test & 10.20 & 45.57 & 13.65 & 256/272 \\
HiBranch & Val & 16.59 & 40.10 & 29.01 & 135/136 \\
HiBranch & Test & 14.06 & 41.67 & 31.17 & 271/272 \\
VesselGPT & Val & 14.20 & 30.52 & 34.69 & 97/136 \\
VesselGPT & Test & 13.28 & 28.65 & 37.37 & 190/272 \\
\bottomrule
\end{tabular*}
\end{table}

\subsection{Visual selection and morphology measurements}
\label{sec:S4_2}
Figure~\ref{fig:generation}(a,b) uses independent generated shapes and unpaired real references. Examples are selected post hoc for recognizable anatomy, legible branching, and limited fragmentation, using the same visual criteria for each generator; they are not random samples. Each anatomy shares a physical display scale and anterior view across methods, without individual size normalization. A dash denotes unevaluated coverage, distinct from a recorded empty mask.

Panel (c) includes 1,349 real and 1,345 measurable HiBranch Test outputs (1,349 planned). After hole filling, largest-component skeletonization, terminal pruning, and degree-two merging, we measure branch count, total length, and the median of per-branch median interior radii. Length/radius are in millimeters; cases have equal weight within anatomy. Boxes show quartiles/medians, with 1.5-IQR whiskers, retained outliers, and logarithmic axes. These are descriptive distributions; codes for one or more rooted trees do not guarantee rendered-mask topology.

\FloatBarrier\section{Hierarchical and attribute control}
\label{sec:S5}
\subsection{Fixed variables and measurement space}
\label{sec:S5_1}
HiBranch supports controllable generation across all seven anatomies through the shared branch-aligned representation. Main Fig. 1 illustrates seven-anatomy locally constrained sampling; main Fig. 5 and Table 2 report the four-anatomy control evaluation.

L0 decodes fixed topology, root pose, geometry, and surface codes. L1 fixes topology, pose, and geometry and samples surface codes. L2 fixes topology and pose and samples geometry and surface codes. Main Table 2b evaluates alignment with the source reference using the equal-entry median aggregation. Val coverage is 613/613, 613/613, and 611/613 for L0/L1/L2; Test coverage is 1,177/1,177, 1,177/1,177, and 1,168/1,177. L2 is conditioned generation, not recovery of all details of the source shape.

Each experiment requests one of five attributes independently. Generated slots pair with real cases from the evaluated split within each source dataset. Code guidance uses the paired real code measurement; mask selection uses the paired real mask measurement. Targets thus share a case but differ in definition. Errors are divided by anatomy-specific training-pool standard deviations, excluding internal selection/calibration subsets. Main Fig. 5 measures geometric codes; Table 2a measures rendered masks, whose attributes can change through decoding and skeletonization.

\subsection{Attribute definitions in code and mask space}
\label{sec:S5_2}
Table~\ref{tab:S5_definitions} specifies both spaces. Real masks, HiBranch, and VesselTok share hole filling, largest-component extraction, skeletonization/pruning, and root assignment to the thickest terminal branch. This pipeline need not identify the same root or bifurcation as the code representation.

For sampled curve segments with midpoints $\vect m_\ell$ and lengths $w_\ell$, define
\begin{equation}
 \overline{\vect m}=\frac{\sum_\ell w_\ell\vect m_\ell}{\sum_\ell w_\ell},\qquad
 h_{\rm size}=\left(\frac{\sum_\ell w_\ell\|\vect m_\ell-\overline{\vect m}\|^2}{\sum_\ell w_\ell}\right)^{1/2}.
\end{equation}
Here $\ell$ indexes segments, $\overline{\vect m}$ is their arc-length-weighted centroid, and $h_{\rm size}$ is the radius of gyration, measuring spatial extent in millimeters rather than volume. Each code-space branch is sampled at 16 curve parameters. The mask analogue uses 2,048 points sampled uniformly in arc length, with equal point weights. The code-space guidance treats $w_\ell$ as constants during differentiation, while recomputing their values for each shape.

\begin{table}[H]
\centering\small
\caption{Attribute definitions used by the existing control evaluation. Differences between code and mask measurements are retained; neither set of recorded results is recomputed.}
\label{tab:S5_definitions}
\setlength{\tabcolsep}{4pt}
\begin{tabular}{@{}p{0.85in}p{2.70in}p{2.95in}@{}}
\toprule
Attribute & Code space (main Fig. 5) & Rendered-mask space (main Table 2)\\
\midrule
Size (mm) & Arc-length-weighted radius of gyration of curve-segment midpoints. & Radius of gyration of arc-length-sampled skeleton points.\\
Root radius (mm) & Maximum scale $s_b$ over root branches. & Mean skeleton radius of the designated root branch.\\
Length (mm) & Sum of sampled branch-curve lengths. & Sum of branch lengths after three-point polyline smoothing.\\
Tortuosity & $\sum_b\ell_b/\sum_b d_b$, where $\ell_b$ is curve length and $d_b$ is endpoint chord length. & $\sum_b\ell_b/\sum_b(\ell_b/D_b)$ over finite positive branch ratios $D_b$ and lengths; $D_b$ is branch length divided by chord length.\\
Angle (degrees) & Angle between the chord directions of the two largest descendant subtrees at the principal bifurcation. & First breadth-first bifurcation angle between the initial directions of the two thickest child branches.\\
\bottomrule
\end{tabular}
\end{table}

The code-space principal bifurcation follows single-child branches from the root with the largest descendant subtree. Missing bifurcations give undefined angles; invalid branch ratios preclude tortuosity. Mask-measurement failures remain unavailable. Selection ranks finite errors for the requested attribute, not full-shape similarity; normalization is anatomy- and measurement-space-specific.

\subsection{Candidate budgets and finite counts}
\label{sec:S5_3}
HiBranch and VesselTok each receive eight candidates for rendered-mask selection, distinct from single-candidate guidance. Table~\ref{tab:S5_attributes} gives finite counts for main Table 2. Each arm averages its own finite subset (Test length: 1,033 guided versus 1,168 unguided), not a shared intersection. Invalid candidates have infinite cost; all-invalid sets retain the first candidate with unavailable measurement.
\begin{table}[H]
\centering\small
\caption{Exact finite-mask counts underlying main Table 2a. Planned totals are 613 (Val) and 1,177 (Test) for each requested attribute; (8) denotes eight-candidate selection.}
\label{tab:S5_attributes}
\begin{tabular*}{\textwidth}{@{\extracolsep{\fill}}llrrrrr@{}}
\toprule Split & Method & Size & Root radius & Length & Tortuosity & Angle\\\midrule
Val & HiBranch unguided & 608 & 608 & 608 & 608 & 607\\
Val & HiBranch code guidance & 613 & 607 & 515 & 605 & 605\\
Val & HiBranch mask selection (8) & 613 & 613 & 613 & 613 & 612\\
Val & VesselTok unguided & 610 & 610 & 610 & 610 & 610\\
Val & VesselTok mask selection (8) & 613 & 613 & 613 & 613 & 613\\
Test & HiBranch unguided & 1168 & 1168 & 1168 & 1168 & 1162\\
Test & HiBranch code guidance & 1176 & 1168 & 1033 & 1167 & 1162\\
Test & HiBranch mask selection (8) & 1177 & 1177 & 1177 & 1177 & 1177\\
Test & VesselTok unguided & 1172 & 1172 & 1172 & 1172 & 1172\\
Test & VesselTok mask selection (8) & 1177 & 1177 & 1177 & 1177 & 1177\\
\bottomrule\end{tabular*}\end{table}

\paragraph{Illustrations.} Main Fig. 5 shows four hierarchy cases and six unguided/guided pairs at shared physical scales. These are sampling states, not target shapes. Control uses the base generator, not G12$^\prime$ candidate selection.

\paragraph{First-page examples.}
Main Fig. 1 shows controllable generation for airway, pulmonary, coronary, hepatic, cerebral, aortic, and mesenteric structures using additional local geometry constraints, distinct from the original L2 evaluation. The frozen B4 model receives the anatomy class and root pose. Topology, both endpoints of every branch, and branch scales are retained. After each denoised prediction, each interior cubic control point is projected into a ball around its input value with radius $\delta_b=\min(1\,\mathrm{mm},0.08L_b)$, where $L_b$ is the input branch arc length; the endpoints are restored and the curve is re-encoded. Surface codes remain sampled. The bounds apply to curve geometry, not decoded surface distance. One fixed seed is used per anatomy; these seven illustrations do not alter the original control cohort or statistics. Views are recentered and share a physical display scale within each anatomy.

The teaser uses cases distinct from the later main-paper experimental figures. Reconstruction and completion examples are selected from archived predictions; control examples follow the same local-geometry constraint and fixed-seed protocol above. These illustrative selections do not change quantitative cohorts or results.

\FloatBarrier\section{Subtree completion: protocol and extended results}
\label{sec:S6}
\subsection{Partial inputs, conditions, and metric definition}
\label{sec:S6_1}
Mild/moderate/severe tiers remove 5--15\%/15--35\%/35--65\% of leaves (archived t10/t25/t50), not volume. Registered cut locations identify interfaces for stub matching; defect localization is outside this setting. Completion uses the corrected representation and base geometry/surface generator with topology-conditioned sampling.

Let $L$ be the full reference, $O$ the observation, $H$ the missing mask, and $P$ a predicted completion. Their skeletons are $S_L,S_P$; $O^+$ and $H^+$ are two-voxel 26-neighbor dilations of $O,H$. Missing-reference centerline points are $S_L\cap(H\setminus O^+)$, while proposed additions are $S_P\setminus O^+$. Precision and recall match these sets within 2\,mm in physical coordinates; $F_1^{\rm miss}$ is their harmonic mean. This readout was added to frozen predictions without Test threshold tuning. One input per split has an empty target centerline and remains undefined.

Observed-region Dice is
\begin{equation}
 D_O=\operatorname{Dice}(P\setminus H^+,O\setminus H^+).
\end{equation}
Observed-region scores use all available inputs; the finite/available counts refer to missing-centerline scores. They measure preservation of known structure and complement missing-branch recovery.

\subsection{Information supplied to completion methods}
\label{sec:S6_2}
Table~\ref{tab:S6_inputs} separates each inference interface. All methods retain the reference crop/grid metadata. Known truncation locations do not reveal the missing branch organization to HiBranch; its topology prior samples that organization, using three conditional sweeps and a training-fitted stub-feature likelihood. The GT-topology diagnostic supplies reference-derived subtrees to the same partial inputs, retaining observed tokens and the geometry/surface sampling and decoding pipeline. Endpoint geometry matches subtrees to stubs; unmatched stubs receive no subtree. It measures recovery with missing topology supplied. The implicit baselines additionally use the synthetic deletion mask $H$ to avoid treating missing tissue as observed background. This is reference-derived side information beyond a truncation interface, not a mask inferred from $O$.
\begin{table}[H]
\centering\small
\caption{Completion inputs and frozen adapters. These are method-specific interfaces, not identical information budgets. $K$ is the number of evaluated outputs per input.}
\label{tab:S6_inputs}
\setlength{\tabcolsep}{4pt}
\begin{tabular}{@{}p{1.05in}p{3.65in}p{1.8in}@{}}
\toprule Method & Inference information and representation & Fit / output\\\midrule
HiBranch & Encoded observation and registered interfaces; inferred missing topology & B4; 50 DDIM steps; $K=4$\\
Retrieval & Same observed branches/interfaces; same-anatomy training templates & Rigid alignment and graft; $K=1$\\
PoinTr / AdaPoinTr & 2,048 points sampled from the observed surface; crop-box normalization; no explicit interface or $H$ input & Frozen completion network; point-to-mask conversion; $K=1$\\
IF-Net & Observed mask on a $128^3$ grid; crop-box normalization; no explicit interface or $H$ input & Epoch-10 network; occupancy decoding; $K=1$\\
DeepSDF & Observed-surface samples filtered using $H^+$ and distances to $H$; center/scale from the full reference mesh & Official z256, epoch 2,000; 800 latent-fit steps; $K=1$\\
DGCI & Observed-surface samples and off-surface samples filtered using $H^+$ and distances to $H$; crop-box normalization & Anatomy-specific 128-D model; 5,000 latent-fit steps; $K=1$\\
\bottomrule
\end{tabular}
\end{table}
DeepSDF uses the official test-sampling distribution on the observed mesh, excluding $H^+$; interior samples nearer $H$ are discarded and exterior samples nearer $H$ use a free-space hinge. Its fit uses 8,000 samples/step, learning rate $5\times10^{-3}$, Gaussian latent initialization with standard deviation 0.01, truncation 0.1, and latent regularization. DGCI discards samples in $H^+$ or closer to $H$ than the observed surface; fitting uses learning rate $10^{-4}$, batch 32, normal initialization, seed zero, and bf16. Their output masks use no largest-component cleanup.

PoinTr/AdaPoinTr and IF-Net train on training-only synthetic partial/full pairs from three tiers and two cut seeds. Point outputs are converted by a ball union, hole filling, and compensating erosion, with radius five times the median unique-point nearest-neighbor spacing. This factor was fixed on 225 training reference point clouds before evaluation. Retrieval uses two rigid-alignment starts and 25 trimmed ICP iterations, selects by observed-anchor distance, and grafts the matched template subtree without scoring the missing reference. These adapters are fixed across Val/Test; low scores describe the complete adapted mask-output pipeline.

\subsection{Aggregation and coverage}
\label{sec:S6_3}
For method $m$, input $j$, candidate $k$, and tier $t$, the main statistic is
\begin{equation}
 \overline F_m=\frac13\sum_t\frac1{|I_t^{\rm finite}|}
 \sum_{j\in I_t^{\rm finite}}\frac1{K_m}\sum_{k=1}^{K_m}F_{m,j,k}.
\end{equation}
Here $F_{m,j,k}$ is the missing-centerline score, $K_m$ the method's candidate count, and $I_t^{\rm finite}$ the inputs with finite scores in tier $t$. The aggregate $\overline F_m$ averages candidates, inputs, then the three tiers equally. Formula indices $k=1,\ldots,K_m$ correspond to stored indices $0,\ldots,K_m-1$. HiBranch and the GT-topology diagnostic have $K=4$; other methods have $K=1$. There is no best-of-four selection against the reference. Val has 1,555 inputs (694/555/306 by tier), with 1,554 defined missing-centerline scores. Test has 2,841 inputs (1,331/1,035/475), with 2,840 defined scores. The DGCI Test cohort contains 210 inputs, 209 with finite target centerlines, and all methods are compared on exactly those inputs in main Table 3b.

DGCI has 224 available Val outputs: 210 registered inputs plus 14 fixed-gallery additions. Table~\ref{tab:S6_validation} uses the strict 210-input matched cohort; the 14 extra cases are excluded from it. The GT-topology diagnostic supplies unavailable missing-structure information and is not a deployable baseline or a mathematical upper bound.

\begin{table}[!htbp]
\centering\small
\caption{Validation completion, complementing main Table 3 (Test). Scores are percentages with candidate averaging followed by equal-tier averaging. Full-cohort finite/available counts are 1,554/1,555; the strict DGCI-matched cohort has 210/210. $^\dagger$GT topology is a privileged diagnostic.}
\label{tab:S6_validation}
\begin{tabular*}{\textwidth}{@{\extracolsep{\fill}}llrrrr@{}}
\toprule & & \multicolumn{2}{c}{Full cohort} & \multicolumn{2}{c}{Strict DGCI cohort}\\
\cmidrule(lr){3-4}\cmidrule(lr){5-6}
Method & $K$ & $F_1^{\rm miss}$ & $D_O$ & $F_1^{\rm miss}$ & $D_O$\\\midrule
NN retrieval & 1 & 9.47 & 84.22 & 6.40 & 78.74\\
PoinTr & 1 & 0.02 & 71.70 & 0.05 & 71.91\\
AdaPoinTr & 1 & 6.88 & 27.29 & 4.96 & 31.33\\
IF-Net & 1 & 3.24 & \textbf{90.58} & 2.66 & \textbf{89.06}\\
DeepSDF & 1 & 1.88 & 55.03 & 1.87 & 49.50\\
DGCI & 1 & --- & --- & 1.43 & 28.86\\
HiBranch & 4 & \textbf{12.51} & 87.00 & \textbf{7.29} & 83.82\\
GT-topology reference$^\dagger$ & 4 & 16.02 & 88.47 & 9.84 & 86.76\\
\bottomrule\end{tabular*}\end{table}

\subsection{Selection and local comparisons in main Fig. 6}
\label{sec:S6_4}
Main Fig. 6 selects cases post hoc by HiBranch $k=0$ missing-region $F_1$ among DGCI-covered Test inputs, followed by visual inspection. All methods use the same input and $k=0$; quantitative results average candidates.

Gray/orange encode location relative to the observation, not correctness. Boxes 1/2 link the airway upper-lobe branch cluster and coronary side-branch junction to matched close-ups. Each row shares its camera and physical window. Displayed $F_1$ scores cover the full missing region.

\FloatBarrier
\end{document}